\documentclass{article} 

\usepackage{iclr2027_conference,times}

\usepackage{amsmath,amsfonts,bm}

\def\eqref#1{equation~\ref{#1}}

\def\1{\bm{1}}

\DeclareMathAlphabet{\mathsfit}{\encodingdefault}{\sfdefault}{m}{sl}
\SetMathAlphabet{\mathsfit}{bold}{\encodingdefault}{\sfdefault}{bx}{n}

\usepackage{hyperref}
\usepackage{url} 
\usepackage{graphicx}
\usepackage{booktabs}
\usepackage{subcaption}
\usepackage{multirow}
\usepackage{xcolor}
\usepackage{booktabs,longtable,array}
\usepackage{tcolorbox}
\usepackage{cleveref}
\usepackage[T2A,T1]{fontenc}
\usepackage[utf8]{inputenc}
\usepackage{fontawesome5}

\newcommand{\cyr}[1]{{\fontencoding{T2A}\fontfamily{cmr}\selectfont #1}}

\tcbuselibrary{breakable,skins}

\graphicspath{{figures/}}

\newcommand{\cam}[1]{{\color{purple}[CM]: #1}}

\newcommand{\Jij}{J_{ij}}
\newcommand{\ho}[1]{ \textcolor{blue}{[HO: #1]}}

\newcommand{\figpanel}[2]{\hyperref[#1]{\ref*{#1}#2}}

\title{To be or not to be: Mutually exclusive\\ features in language models}

\author{%
Cameron McNamee$^{1,*}$, Hadas Orgad$^{2, \dagger}$, Gaia Grosso$^{1,3,4, \dagger}$, Naomi Saphra$^{5}$, Demba Ba$^{1,2}$ \\
$^{1}$John A. Paulson School of Engineering and Applied Sciences, Harvard University, \\
$^{2}$Kempner Institute, Harvard University, 
$^{3}$MIT Laboratory for Nuclear Science,\\
$^{4}$NSF AI Institute for Artificial Intelligence and Fundamental Interactions, 
$^{5}$Boston University \\
$^\dagger$equal contribution, 
$^*$Correspondence: \texttt{cmcnamee@g.harvard.edu}\\
\href{https://github.com/cmcnamee-crisp/sae-coactivation-graphs}{\faGithub\ \texttt{github.com/cmcnamee-crisp/sae-coactivation-graphs}} 
}

\iclrfinalcopy

\begin{document}

\maketitle

\begin{abstract}
{
Sparse autoencoders have become a widespread tool for discovering interpretable and causally relevant features in language models.
Standard practice treats these features in isolation, leaving the structure of their relationships unexplored.
We study these relationships through feature co-activation graphs, focusing on a particular suppressive relationship that we call \textbf{mutual exclusivity}: features that occur in similar contexts \textit{but not together}.
Across a wide range of models varying in size, we consistently find that mutually exclusive (ME) features form interpretable groups whose members represent alternative values of a common semantic type, such as pronouns, compass directions, and languages, to name a few.
These groups exhibit consistent geometric structure: their decoder directions are highly similar, placing alternative values within narrow regions of activation space.
Finally, we show that these features are causally relevant to model behavior by swapping a feature with one of its ME counterparts. This replacement predictably moves the model's output toward the concept represented by the swapped feature.
Together, our findings demonstrate that studying relationships among features reveals structure in model representations and mechanisms that are difficult to discover by studying features in isolation.
}
\end{abstract}

\section{Introduction}
\label{sec:intro}

Sparse autoencoders (SAEs) have become a widely used tool for identifying interpretable features in language models \citep{bricken2023monosemanticity, cunningham2024sparse, templeton2024scaling, gao2025scaling}.
They offer a way to break complex model activations into more understandable components, or features, with the hope that these components can reveal what information models represent, providing targets for analyzing or controlling their behavior \citep{marks2025sparse, arad-etal-2025-saes, yeon2025gsae}.
Features, however, are typically analyzed in isolation, one at a time.
Model computation depends not only on which features activate, but also on how they relate and interact. 
Despite this, little is known about the collective structure of SAE features.
A burgeoning and exciting line of work has begun to study interactions between features \citep{li2025geometry, prieto2026correlations}.
Prior work has focused primarily on positive co-activation \citep{bhalla2026do, prieto2026correlations, li2025geometry, park2025the, fel2026blocksparse}, while suppressive relationships between features have received much less attention.
A natural object to construct in order to study feature relationships more broadly is a co-activation graph~\citep{bhalla2026do}: a graph with SAE features as nodes and weighted edges capturing statistical dependency between their activation patterns. 
Such a graph describes not only which features tend to co-occur, but also which features tend not to. 

\begin{figure}[t]
    \centering
    \includegraphics[width=1.0\linewidth]{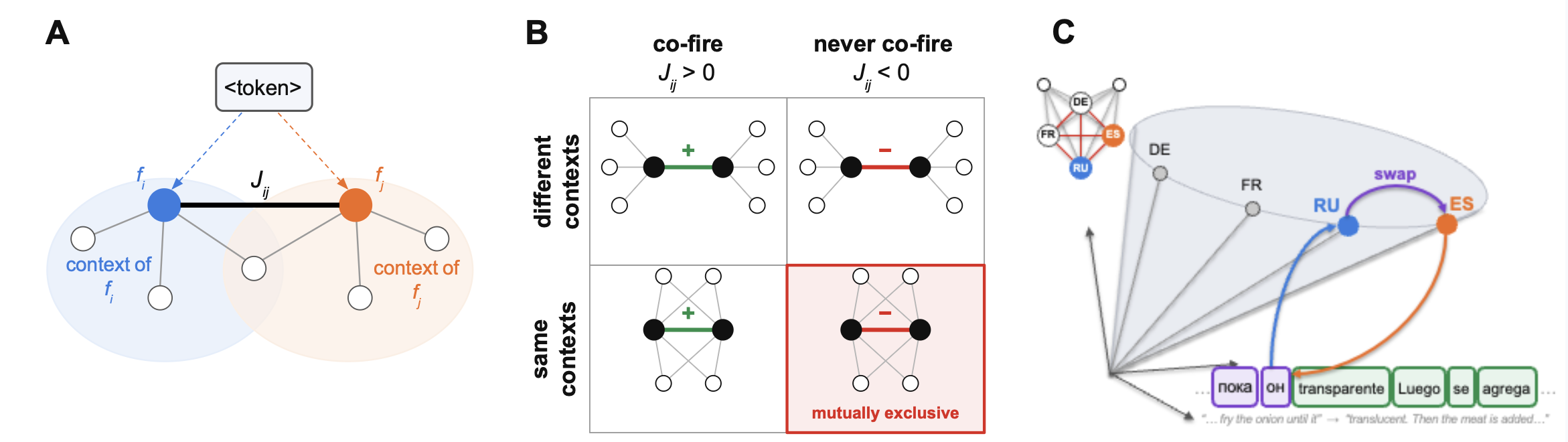}
    \caption{\textbf{Mutually exclusive features in the co-activation graph of SAE features.} 
    \textbf{(A)} We fit an Ising model to SAE feature activations, yielding a \emph{co-activation graph}. Nodes are features $f_i$; edges are couplings $J_{ij}$ measuring the dependence between features. The shaded regions mark the neighborhoods of features $f_i$ and $f_j$, i.e.\ their context.
  \textbf{(B)} Two graph properties characterize each feature pair: the sign of the direct coupling (columns) and the overlap of the pair's neighborhoods (rows). Pairs that share contexts but have strongly negative coupling (red) are \emph{mutually exclusive.}
  \textbf{(C)} Different languages form a mutually exclusive \emph{clique}, arranged on a cone in activation space. Swapping the Russian feature for the Spanish feature translates the output without damaging the semantics of the generation. 
  }
    \vspace{-1em}
    \label{fig:fig1}
\end{figure}

\begin{figure}
    \centering
    \includegraphics[width=\linewidth]{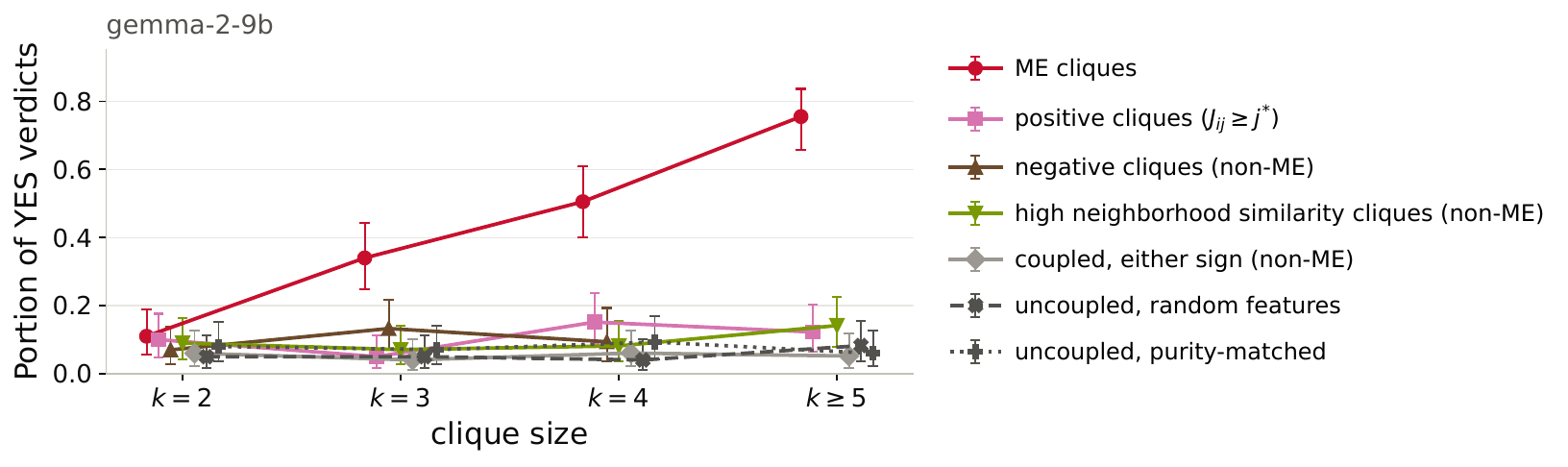}
    \caption{\textbf{Are features in a clique all values of a single type?} We ask an LLM judge to provide a description of a set of $k$ features and a verdict as to whether all the features appear to be values of a single type. The verdict is a 3-value outcome among \{\texttt{YES, PARTIAL, NO}\}. We test whether the LLM judge can distinguish ME cliques from other sets of features by assigning a \texttt{YES} verdict more often. We report the portion of ME cliques which receive a \texttt{YES} verdict across a range of $k$. As a comparison, we perform the same judgment on non-ME cliques and uncoupled groups of features (see Appendix~\ref{app:subsec_me_interp} for more details). The rate of ME cliques receiving a \texttt{YES} verdict is significantly higher than any of the other controls and is the only one to increase with clique size. Error bars are Clopper-Pearson 95\% confidence intervals. Other models are shown in Figure~\ref{fig:yes_panel}.}
    \label{fig:yes_verdict_9b}
\vspace{-1em}
\end{figure}

We study a particular suppressive relationship, which we call \textit{mutual exclusivity}.
Two features are mutually exclusive (ME) when they are negatively coupled---activation of one is associated with reduced activation of the other---while sharing similar co-activation neighborhoods.
Intuitively, these features occur in similar contexts, but not together (see Figure~\figpanel{fig:fig1}{B}).
Across four language models spanning three different SAE architectures, we construct co-activation graphs and identify interpretable ME sets (pairs and cliques), e.g., digits 0-9, pronouns, months, languages, sports, compass directions (Table~\ref{tab:cliques_main}).
\textbf{Cliques of mutually exclusive features often correspond to alternative values of a common high-level type}, more so for larger cliques (Figure~\ref{fig:yes_verdict_9b}), suggesting \textbf{they capture decision points in the model's generation process}.


These features also exhibit a consistent geometric structure: decoder directions within ME cliques have high cosine similarity, forming narrow cones in activation space. 
Superposition~\citep{elhage2022superposition} states that two features which never co-activate need not be orthogonal, meaning their directions \emph{could} be close together. 
We find a stronger pattern: when such features also occur in similar contexts, they \emph{are} close together.

Finally, we test whether this structure has a causal role in model behavior.
When one active feature is replaced by another member of its ME clique, the model's output shifts toward the concept represented by the replacement feature (see Figure~\figpanel{fig:fig1}{C} for an illustrative example).
\textbf{Compared with features identified using a standard activation-based selection method, substitutions between ME features produce a stronger targeted steering effect and are able to do so in later layers.}

Together, these results establish mutual exclusivity as a useful criterion for discovering interpretable and causally relevant groups of SAE features.
More broadly, we have added to our understanding of SAE features as a collective rather than a dictionary of independently meaningful directions.
We demonstrate that relationships among features can reveal higher-level organization, including sets of alternative values and the choices between them that shape model computation.

\section{Related Work}
\label{sec:related}
Language models represent more concepts than they have orthogonal directions by storing features in superposition \citep{elhage2022superposition}. Under the linear representation hypothesis, each concept corresponds to a direction in activation space~\citep{park2024linear}. 
SAEs recover such directions by learning a sparse, overcomplete dictionary~\citep{cunningham2024sparse, bricken2023monosemanticity, templeton2024scaling, gao2025scaling, rajamanoharan2024jumprelu, bussmann2024batchtopk}, and they have become the standard tool for decomposing model activations into features~\citep{sharkey2025open}.

Despite the popularity of SAEs, a growing body of work finds that many high-level concepts are not single directions. 
Concepts can be stored as convex regions~\citep{park2025the, fel2025rabbit, tvetkova2025convex} or on low-dimensional manifolds~\citep{modell2026the, kantamneni2025trigonometry, gurnee2025manifolds, karkada2026symmetry, feucht2026arithmetic, sarfati2026shape}, such as the circles traced out by days of the week ~\citep{engels2025notall}. This has motivated work on how groups of SAE directions jointly capture such concepts~\citep{bhalla2026do}, and new featurizers that move beyond single directions~\citep{francel2026smixae, dalili2026subspace, shafran2026from, huang2026decomposing, fel2026blocksparse}.

Co-activation has been used to recover groups of related features \citep{you2020graph}.
\citet{prieto2026correlations} show that correlated features are arranged according to their co-activation patterns, which makes the interference between their directions constructive rather than noise to be filtered out.
At a coarser scale, SAE features that co-occur have been found to cluster spatially into functional ``lobes''~\citep{li2025geometry}. 
\citet{bhalla2026do} show that SAEs can capture a concept manifold by grouping in two ways: globally, with a compact group of features whose span contains the manifold, or locally, with features that each tile a small region of it.
Block-sparse featurizers build this grouping into the architecture by forcing groups of directions to activate together~\citep{fel2026blocksparse}.

Several other works incorporate relationships between features directly into the SAE architecture~\citep{muchane2025, bussmann2025learning, cao2026tree, luo2026atoms}.
\citet{muchane2025} build a mixture-of-experts-style SAE with a type--value structure, motivated by the geometric findings of \citet{park2025the}.
\citet{bussmann2025learning} train nested dictionaries with Matryoshka SAEs, citing feature absorption~\citep{chanin2024a} as a key problem of flat SAEs.
This encourages general features to be learned alongside their specializations, though direct dependence between features is not enforced.
\citet{luo2026atoms} and \citet{cao2026tree} organize features into trees, allowing a child feature to fire only if its parent also fires. 
Rather than imposing structure through the architecture, we study a flat SAE dictionary and estimate the suppressive relationships between its features directly.

All the above prior work concerns \emph{positive} associations: features that fire together are grouped together.
Inhibitory relationships between SAE features have mostly been studied through the lens of feature splitting and absorption~\citep{bricken2023monosemanticity, chanin2024a}. 
Attribution graphs have been used to find inhibitory relationships between cross-layer transcoder features~\citep{ameissen2025, lindsey2025, dunefsky2024transcoders}, though the authors of \citet{ameissen2025} note that attribution in general does a poor job of capturing inhibition and varies between prompts. 
Here, we study suppressive relationships directly between features at the corpus level, as a statistic of feature co-activation.

\section{Method}
\label{sec:method}
\subsection{Ising model}\label{subsec:ising}

Consider an LLM with an SAE of width $N$. 
Each token passed through the LLM activates only a small subset of the SAE features, yielding a sparse vector $\mathbf{z}\in \mathbb{R}_{\geq 0}^N$. We discretize $\mathbf{z}$ to obtain $\mathbf{s} \in \{-1,1\}^N$ by mapping $\mathbf{z}_i$ to $1$ if $\mathbf{z}_i> 0$ and $-1$ otherwise.

The Ising model \citep{ising1925beitrag} describes how features relate while making minimal assumptions on the structure of their interactions~\citep{jaynes1957information}. It assigns each discretized vector a score
\begin{equation}
  p(\mathbf{s}) \propto \exp\Big(\sum_{i=1}^N h_i \mathbf{s}_i + \sum_{i<j} \Jij \mathbf{s}_i \mathbf{s}_j\Big),
\end{equation}

$h_i$ is a per-feature term reflecting how often feature $i$ fires on its own, and $\Jij$ is a pairwise coupling added whenever features $i$ and $j$ are conditionally dependent~\citep{besag1974spatial}. $J$ is symmetric and zero along the diagonal, providing us with a weighted, undirected graph, which we call the \textbf{co-activation graph}. The entries of $J_i$ are feature $i$'s connections to its neighbors. The subset of positively coupled neighbors to feature $i$ will be denoted $J_i^+$. Details of how we fit this model are in Appendix~\ref{app:setup}. 

\subsection{Selecting mutually exclusive pairs}\label{subsec:select_me}

We use the co-activation graph to measure two properties of each pair of features $i$ and $j$: their \textbf{direct coupling} $\Jij$, and their \textbf{neighborhood similarity} $\cos(J_i^+, J_j^+)$, i.e.\ the cosine similarity of their positive couplings.

Together, these two properties identify \textbf{mutually exclusive (ME)} pairs: features that occur in the same contexts (high neighborhood similarity) yet rarely or never fire together (strongly negative $\Jij$). Intuitively, such pairs behave like alternative values of the same type, e.g., two features encoding \texttt{East} and \texttt{West}, which appear with similar surroundings but not at the same time.

\begin{figure}[t]
    \centering
    \includegraphics[width=1.0\linewidth]{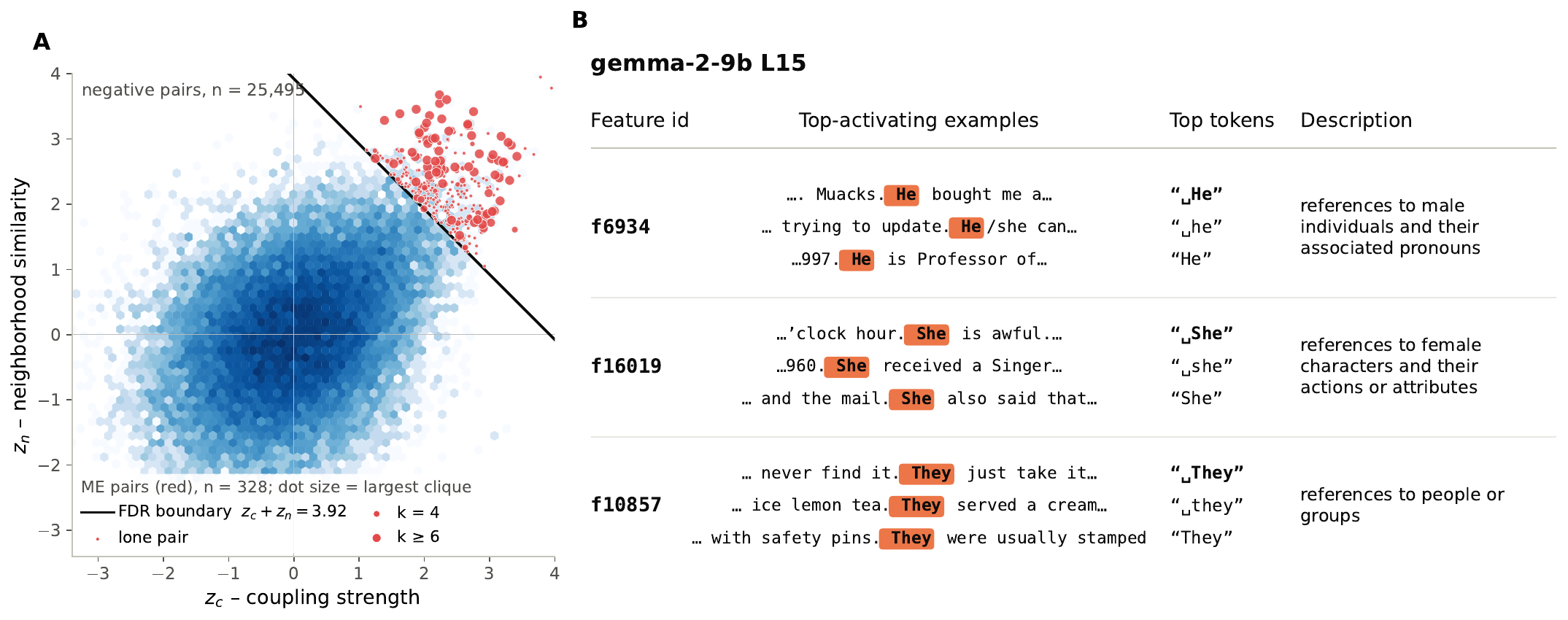}
    \caption{\textbf{Selecting and labeling ME features.} \textbf{(A)} Each point is a pair of features, placed by the rank-based $z$-scores of its negative coupling ($z_c$) and its neighborhood similarity ($z_n$). The blue 2D histogram shows the density of all negatively coupled pairs. Pairs above the solid black line $z_c + z_n = \tau^*$ are selected as ME (red dots, sized according to the largest clique they belong to). The threshold $\tau^*$ is chosen so that the false discovery rate, estimated against coupling-permuted null graphs, is at most $5\%$. 
    \textbf{(B)} Example of Neuronpedia data used for each ME feature. For each of the feature's top activating examples, we mark the token on which it fires most strongly.}
    \vspace{-1em}
    \label{fig:methods}
\end{figure}

Both properties are continuous metrics, so mutual exclusivity is a matter of degree. To combine them, we convert negative coupling strength and neighborhood similarity to rank-based $z$-scores, $z_c$ and $z_n$, separately for each (model, layer), and define \textbf{ME degree} as their sum. We then select pairs with ME degree greater than $\tau^*$ (\Cref{fig:methods}). The threshold $\tau^*$ is set against a null graph obtained by randomly permuting the couplings of $J$, so that at most $5\%$ of the selected pairs are expected to be false discoveries. The minimum coupling strength for pairs of features that pass this threshold is referred to as $j^*=\min_{(i,j)\in ME}|\Jij|$. Details are in Appendix~\ref{app:me}.

ME pairs do not always exist in isolation. There can exist collections of features, all of which are mutually exclusive. When at least three features are all pairwise ME, we call the collection an \textbf{ME clique}. 
If cliques overlap, we study them separately. 

\subsection{Feature Labeling}
\label{subsec:label_me}
To interpret the features we identify, we use Neuronpedia~\citep{neuronpedia}, which provides top activating examples, LLM-generated descriptions, and top output tokens for each feature (\Cref{fig:methods}).

For each feature, we compute \emph{token purity}: the fraction of top activating examples whose maximally activating token equals the feature's most common activating token. A purity of $1$ means the feature fires maximally on exactly one token.
High purity suggests a \emph{lexical} feature that responds to a small set of tokens, while low purity suggests a \emph{contextual} feature that fires across many different tokens.
We also measure semantic similarity between pairs using the Jaccard similarity of the words in their Neuronpedia descriptions.\footnote{Neuronpedia's top activating examples capture only the extreme tail of a feature's activation distribution, so token purity may not capture the typical behavior of a feature.}

Finally, for each maximal ME clique (including lone pairs), we ask an LLM judge to generate a description of the clique and assign a verdict of \texttt{Yes}, \texttt{Partial}, or \texttt{No}, indicating if the description provided describes all the features in the clique as alternative values of a shared type. A description of the baselines we compare against is in Appendix~\ref{app:subsec_me_interp}. The judge prompt is shown in Appendix~\ref{app:prompt}.

\subsection{Steering}

To test whether ME features play a causal role in model computation, we intervene by substituting one feature for another in the same clique.
For an ME pair with source and target features $f_s,f_t$, we construct matched prompts $x_s,x_t$ which activate features $f_s$ and $f_t$ respectively. 
The prompts are chosen such that the model's subsequent prediction depends on this value.
Importantly, we intervene at the token position itself, modifying its upstream representation and the implicated computation rather than directly steering the later output.

For example, consider an ME pair corresponding to the tokens \texttt{3} and \texttt{4}. We use the matched prompts
\begin{equation}
x_s = "\texttt{3 + 2 =}", \qquad
x_t = "\texttt{4 + 2 =}".
\end{equation}
We intervene on the representation of \texttt{3} in $x_s$, substituting its feature with the feature for \texttt{4}.
The desired downstream effect is a shift in the model's next-token prediction from \texttt{5} toward \texttt{6}. 


Let $z_s[i]$ be the activation of $f_s$ at position $i$, and $W_s,W_t$ the SAE decoder directions of the source and target features. At layer $L$, we replace the source feature with the target feature at equal activation strength:
\begin{equation}
    h_L[i] \leftarrow h_L[i] + z_s[i](W_t-W_s)
\end{equation}
which removes the contribution of the source feature and adds the target feature with the same activation magnitude.


We compare each swap with \emph{vanilla} features, chosen for each token by a standard activation-based procedure~\citep{templeton2024scaling, wu2025axbench} that picks the highest-activating feature for the token of interest. 
This comparison is meant to demonstrate the added benefit of considering feature interactions for causal intervention.
More details are given in Appendix~\ref{app:steering}.

We measure each intervention by how much of the gap between the source and target next-token probability distributions it closes. Let $p_{\mathrm{swap}}(\cdot \mid x_s)$ be the distribution after the intervention and $d$ the $\ell_1$ distance between distributions. The \emph{gap closure} is
\begin{equation}
GC = 1 - \frac{d\big(p_{\mathrm{swap}}(\cdot \mid x_s),\, p(\cdot \mid x_t)\big)}{d\big(p(\cdot \mid x_s),\, p(\cdot \mid x_t)\big)}.
\label{eq:gc}
\end{equation}
Replacing the prompt itself (evaluating $x_t$) gives $GC=1$, and an intervention with no effect gives $GC=0$. Negative values mean the intervention moved the distribution away from the target.

\subsection{Experimental Setup}
\label{sec:setup}
We study four LLMs: GPT-2 Small~\citep{radford2019language}, Gemma-2-2B and Gemma-2-9B~\citep{team2024gemma}, and Llama-3.1-8B~\citep{grattafiori2024llama}, using publicly available residual-stream SAEs at every layer: Gemma Scope~\citep{lieberum2024gemma}, Llama Scope~\citep{he2024llama}, and the GPT-2 Small SAEs of \citet{bloom2024saetrainingcodebase}. These span three SAE architectures and training protocols (JumpReLU, TopK, and ReLU with $\ell_1$ regularization). We fit co-activation graphs on SAE activations over $2$M tokens from the Pile~\citep{gao2020pile}, using a fixed regularization strength $\lambda = 4\cdot 10^{-4}$ for all models; other values of $\lambda$ give qualitatively similar graphs. Cliques are described and evaluated with GPT-4o-mini~\citep{openai2024gpt4omini}. Full details are in Appendix~\ref{app:setup}.

For each layer of each model, we select ME pairs and characterize them (Section~\ref{subsec:select_me_result}). We (i) interpret cliques and find identities that persist across layers and models (Section~\ref{subsec:label_me_results}), (ii) characterize their geometry in activation space (Section~\ref{subsec:geometry_me_result}), and (iii) test the causal role of ME pairs by substituting one feature for the other (Section~\ref{subsec:steering_me_result}).

\section{Results}
Across models, we find that mutual exclusivity reveals a consistent organization among SAE features.
The strongest ME relationships form semantically coherent cliques, whose members represent alternative values of a shared type.
These cliques exhibit distinctive geometric structure, and swapping between their members causally changes downstream model predictions.
We expand on each of these properties in turn.


\subsection{Characterization of ME pairs and cliques}
\label{subsec:select_me_result}

We select ME features using the procedure introduced in Section~\ref{sec:method}.
Across the four models, we identify a total of $42{,}201$ ME pairs, with the largest clique containing 10 features.
GPT-2 Small yields substantially fewer ME pairs and smaller maximal cliques than the other models. 
We discuss these differences in Appendix~\ref{app:gpt2} and focus primarily on the remaining three models throughout the results. 
The distribution of discovered pairs across layers is summarized in Appendix~\ref{app:par_me_prevalence}.

\paragraph{The co-activation graphs are strongly modular.}
Across all models, the co-activation graphs exhibit substantial community structure.
We partition each graph using the Louvain algorithm~\citep{blondel2008fast} on its positive edges and find modularity roughly four to six times higher than that of random graphs.
This indicates that SAE features are organized into structured communities, motivating a closer examination of the relationships among individual features within this broader organization.
Other graph statistics are in Appendix~\ref{app:graphstats}.

\paragraph{Cliques have higher ME degree than lone pairs.}
We present various statistics for ME pairs and cliques in Figure~\ref{fig:lone_vs_cliques_main} for Gemma-2-2B, and for the rest of the models in Appendix~\ref{app:par_me_prevalence}.
ME pairs that belong to a clique are less common than lone pairs, but they are more strongly mutually exclusive: their features share more similar neighborhoods and have stronger negative couplings.
The stronger degree of mutual exclusivity in cliques suggests that a clique encodes a type: the shared context determines which type is relevant (e.g., digits), and mutual suppression ensures that only one of its possible values, a feature, is active at a time (e.g., \texttt{3}).

\begin{figure}
    \centering
    \includegraphics[width=1.0\linewidth]{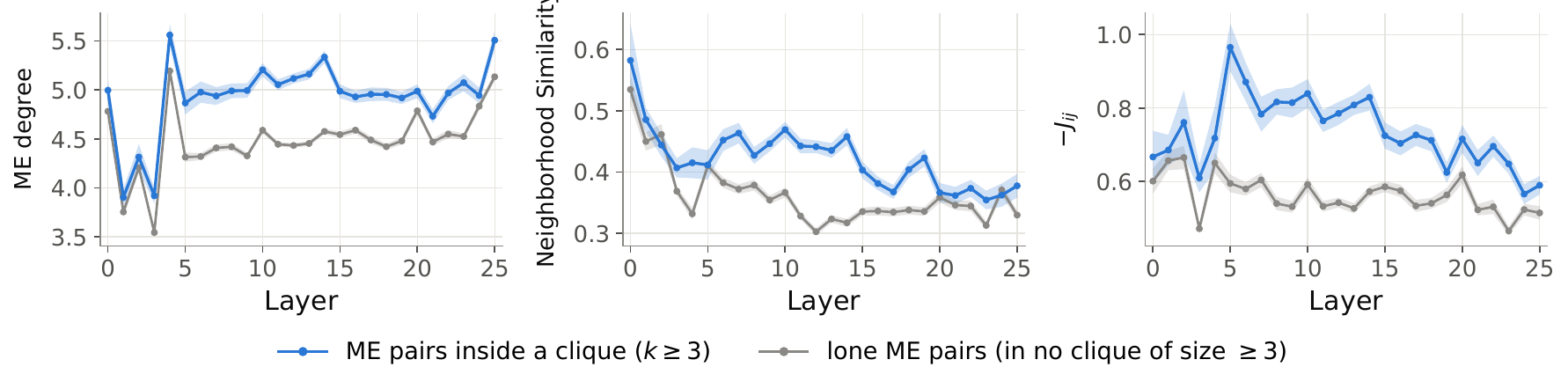}
    \caption{\textbf{Lone ME pairs versus ME pairs in cliques. } We split ME pairs into lone pairs (gray) and pairs that belong to a clique (blue). For Gemma-2-2B, we report the mean ME degree $z_c + z_n$ (left), the mean neighborhood similarity $\cos(J_i^+, J_j^+)$ (center), and the mean coupling strength $-\Jij$ (right) as a function of layer depth. ME pairs in cliques have higher ME degree than lone pairs. }
    \vspace{-1em}
    \label{fig:lone_vs_cliques_main}
\end{figure}

\subsection{Semantic interpretation of ME cliques}
\label{subsec:label_me_results}

We provide a set of representative cliques and their features' top activating tokens in Table \ref{tab:cliques_main}.
Additional cliques are in Appendix~\ref{app:extended_table}.

\begin{figure}[t]
    \centering
    \includegraphics[width=1.0\linewidth]{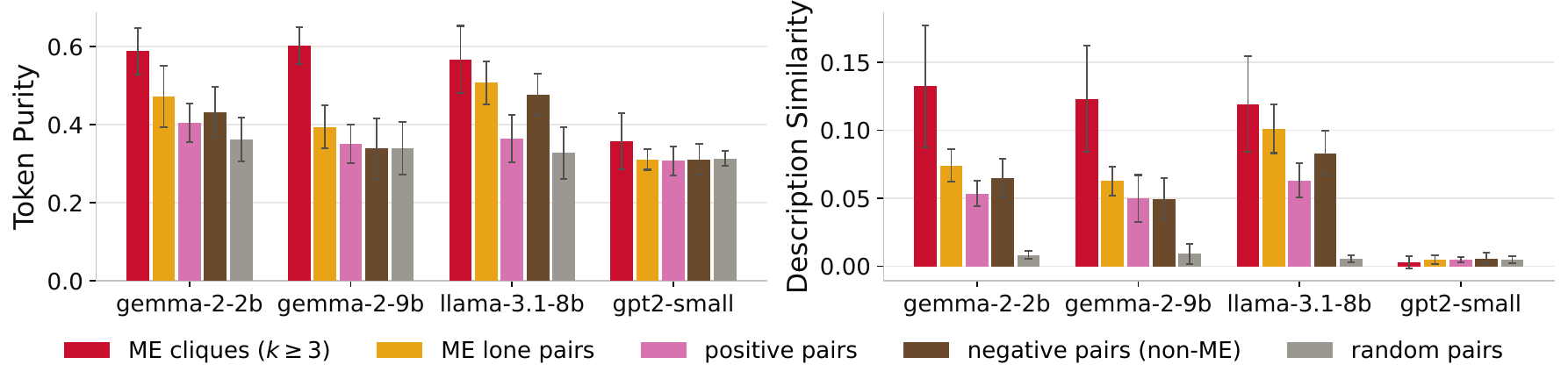}
    \caption{\textbf{Token purity and description similarity between pairs of features.} \textbf{Left:} token purity, i.e.\ how specific a feature is to a single token. Features in ME cliques are more token-pure than other features across models. \textbf{Right:} Jaccard similarity between the word sets of the two features' descriptions, a coarse lower bound on semantic similarity. Pairs in ME cliques are described far more similarly than other pairs, except in GPT-2 Small. Together, these results suggest that an ME clique encodes a single attribute, with each feature specific to one of its values.}
    \vspace{-1em}
    \label{fig:desc_sim}
\end{figure}

\paragraph{ME feature interpretability.}
We use Neuronpedia \citep{neuronpedia} and an LLM judge to interpret ME features.  
We compute token purity (how specific a feature is to a single token, as defined in Section~\ref{subsec:label_me}) and description similarity of features and summarize the findings in Figure~\ref{fig:desc_sim}.
Features in ME pairs are more token-pure than random features, and features in ME cliques are more token-pure than those in lone pairs (Figure~\ref{fig:desc_sim}, left).
ME features also have more similar descriptions (Figure~\ref{fig:desc_sim}, right).
Importantly, this semantic similarity is specific to the mutually exclusive relationship rather than merely to features being statistically related: strongly positively coupled pairs ($J_{ij} \geq j^*$) have substantially lower description similarity, despite frequently co-activating.
\textbf{ME features therefore tend to occupy similar semantic roles}, whereas positively coupled features tend to represent concepts that occur together.

We also analyze five ME cliques in which every member has low token purity (Table~\ref{tab:cliques_main}, bottom block). Their top activating tokens do not provide meaningful descriptions of these features, since a low-purity feature fires on a diverse set of tokens by construction. 
To describe these cliques, we have to rely on the context surrounding where they are active. 
We prompt the LLM judge to identify what is shared and what distinguishes each of the features in the clique, given its firing contexts (Table~\ref{tab:clique_contexts}). 
Our process for selecting the examples we show is described in Appendix~\ref{app:subsec_me_interp}.
We note that the Neuronpedia descriptions of the features in these cliques (reported in Table~\ref{tab:clique_neuronpedia}) disagree with our assessment, 
suggesting that \textbf{there is more to learn about the role of features from analyzing relationships between them.}


\paragraph{Descriptions of ME cliques.}
We use an LLM judge to generate a description for each clique and to assess whether it describes all of the clique's features, as explained in Section~\ref{subsec:label_me}.
The larger a clique is, the more likely it is to receive a \texttt{YES} verdict (Figure~\ref{fig:yes_verdict_9b}). 
We compare ME cliques to a set of baselines which rely on different co-activation properties than mutual exclusivity to construct cliques (Appendix~\ref{app:subsec_me_interp}). 
Among them we consider cliques that are built using only one of the two properties defining mutual exclusion: cliques with negative co-activation but different context (brown upward triangles), and cliques with shared context but no negative co-activation (green downward triangles). 
Only ME cliques rise consistently, suggesting that \textbf{both ME properties are essential to identify features that belong to a single type}.

The trend for ME cliques is notable because larger cliques impose a stricter test: more features must belong to the same type.
Describable cliques also have higher ME degree (Figure~\ref{fig:verdict-vs-quality}), suggesting that semantic coherence and mutual exclusivity go hand in hand: the more strongly features exclude one another, the more clearly they form a single interpretable type.

Taken together, our results support the interpretation of an ME clique as representing a type. Interestingly, this mirrors a distinction between syntagmatic (compositional) and paradigmatic (mutually exclusive) relations in distributional semantics~\citep{sahlgren2006word}: features that co-occur are related but play different roles (e.g., \textit{New} and \textit{York}), whereas features that substitute for one another in the same context are semantically similar (e.g., \textit{Monday} and \textit{Tuesday}).

\begin{table}[t]
\centering
\caption{\textbf{Representative ME cliques.} Tokens are each member's top activating token on Neuronpedia; descriptions are the clique-level LLM descriptions. The bottom five examples are low token purity cliques. The top activating tokens for those do not capture the clique description, since each feature in those cliques activates on a diverse collection of tokens by construction. Therefore, we must rely on more context to describe these cliques (Table~\ref{tab:clique_contexts}).}
\label{tab:cliques_main}
\small
\setlength{\tabcolsep}{6pt}
\setlength{\aboverulesep}{0.2ex}\setlength{\belowrulesep}{0.2ex}
\begin{tabular}{@{}lp{4.9cm}p{6cm}@{}}
\toprule
\textbf{Model/layer} & \textbf{Top activating tokens} & \textbf{Clique description} \\
\midrule
\multicolumn{3}{l}{\textit{High-purity tokens (purity > 50\%)}}\\
Gemma-2-9B/21 & \texttt{3 2 0 9 1 8 4 6 5 7} & digits \\
Gemma-2-9B/15 & \texttt{I it She He We They} & pronouns \\
Llama-3.1-8B/6 & \texttt{West East north} & compass directions \\
Gemma-2-2B/3 & \texttt{June April October March} & months \\
Gemma-2-9B/15 & \texttt{football basketball}\newline\texttt{baseball United} & sports \\
\bottomrule
\multicolumn{3}{l}{\textit{Low-purity tokens (purity < 50\%)}}\\
Llama-3.1-8B/18 & \texttt{mysql @ 5 set} & database (MySQL\slash Oracle\slash Postgres\slash MS SQL) \\
Llama-3.1-8B/16 & \cyr{сдел} \texttt{posterior situ ließ} & different languages (ru\slash es\slash fr\slash de) \\
Llama-3.1-8B/22 & \texttt{Name (). str} & programming language (Python\slash Java\slash JS) \\
Gemma-2-9B/27 & \texttt{for of players with} & sport (football\slash basketball\slash soccer\slash baseball) \\
Llama-3.1-8B/22 & \texttt{, , ,} & Canadian region (BC\slash Ontario\slash Atlantic) \\
\bottomrule
\end{tabular}
\end{table}

\paragraph{The same cliques recur across depth and across models.}
Given the clique-level descriptions, we can investigate if these cliques repeat across layers and if they are shared between models. Digit ($0-9$) cliques are overwhelmingly common, having at least four members in $22/26$ layers in Gemma-2-2B, $40/42$ layers in Gemma-2-9B, and in $18/32$ layers of Llama-3.1-8B. Additionally, we find pronouns (he/she/they) and possessive pronouns (my/our/your/their) across many layers. Prepositions are also repeated, but those cliques are only shared between Gemma-2 models. See Figure~\ref{fig:recurrence} for a layer-wise breakdown of these examples.

\subsection{Geometric Interpretation of ME cliques}
\label{subsec:geometry_me_result}
\begin{figure}[t]
    \centering
    \begin{minipage}[t]{0.66\linewidth}
        \centering
        \includegraphics[width=\linewidth]{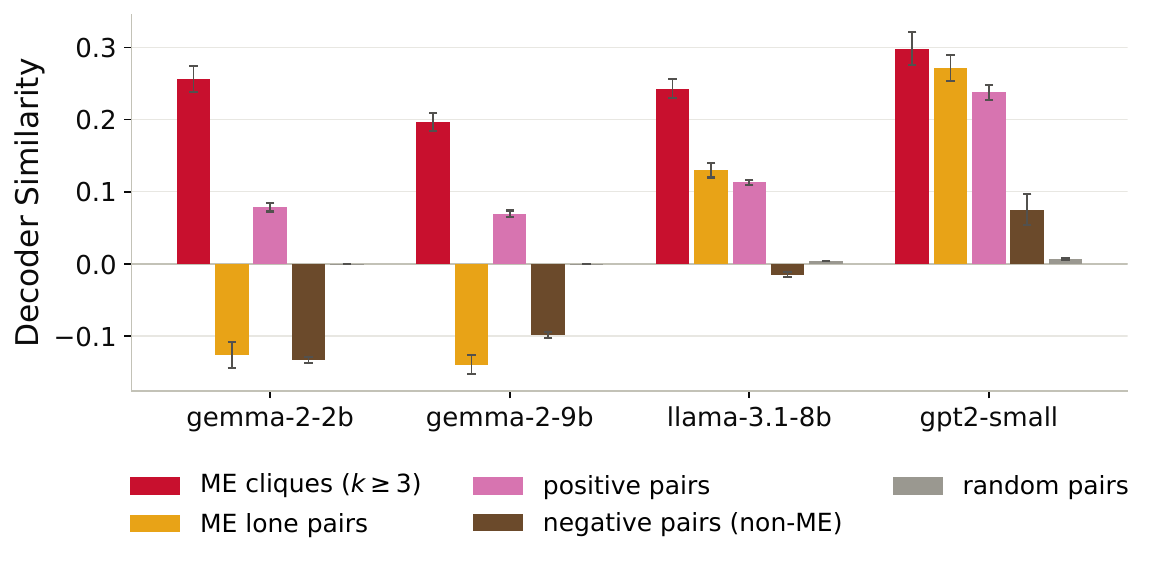}
        \caption{\textbf{Cosine similarity between decoder directions of feature pairs.}
        For each model, we compare ME pairs in cliques, lone ME pairs, strongly positively coupled pairs ($\Jij \geq j^*$), strongly negatively coupled pairs that are not ME ($\Jij \leq -j^*$), and random pairs. ME features in cliques have the most similar decoder directions, consistent with their lying in a shared cone.}
        \label{fig:decoder-sim}
    \end{minipage}\hfill
    \begin{minipage}[t]{0.30\linewidth}
        \centering
        \includegraphics[width=\linewidth]{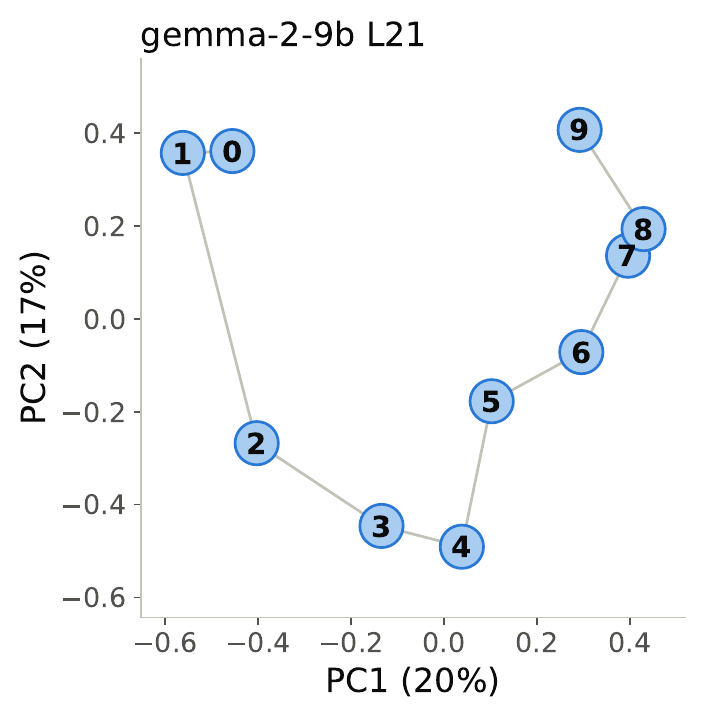}
        \caption{\textbf{2D PCA of the decoder directions of a digit clique} (Gemma-2-9B, layer 21). PC1 orders the digits; PC2 reveals an arc.}
        \label{fig:2d-decoder-example}
    \end{minipage}
    \vspace{-1em}
\end{figure}


\paragraph{ME cliques lie in a cone.}
\Cref{fig:decoder-sim} compares the cosine similarity between decoder directions for different pairings of features.
ME pairs belonging to cliques have the highest decoder similarity, even more aligned than strongly positively coupled pairs.
Because high cosine similarity corresponds to small angles between directions, the features within an ME clique occupy a narrow cone in activation space.
By contrast, negatively coupled pairs that are not ME are anti-aligned or nearly orthogonal in all models, showing that this geometry is not a generic consequence of negative coupling.

\paragraph{High decoder similarity alone cannot discover cliques.}
In recent work, \citet{engels2025notall} identify collections of features by clustering SAE features by decoder direction. 
They report a few interpretable groups of features, which they identify by rejecting hundreds of clusters by hand. 
In their appendix (F.2), the authors suggest that future work might find more interpretable clusters by including activation similarity. 
Here, we adopt such an extension in a principled manner with our Ising model and find far more examples of interpretable collections of features, all without human supervision. 

 

\paragraph{Semantic order is encoded geometrically.}
An ordered clique is a clique whose values have a natural ordering, such as digits, ordinals, or months.
We ask whether this semantic ordering is reflected in the geometry of the decoder directions.
For each ordered clique, we compute the Spearman rank correlation between the values' semantic order and their coordinates along the first principal component.
Across ordered cliques, the first principal component strongly recovers the semantic ordering (\Cref{tab:pc1-rho}), indicating that distinguishing information among clique members is organized within a low-dimensional subspace.
Digit cliques provide a clear example: when projected onto their first two principal components, the decoder directions trace an arc whose positions follow the numerical ordering of the digits (\Cref{fig:2d-decoder-example}).
See Appendix~\ref{app:geo_interp} for more examples.

\begin{figure}
    \centering 
    \includegraphics[width=\linewidth]{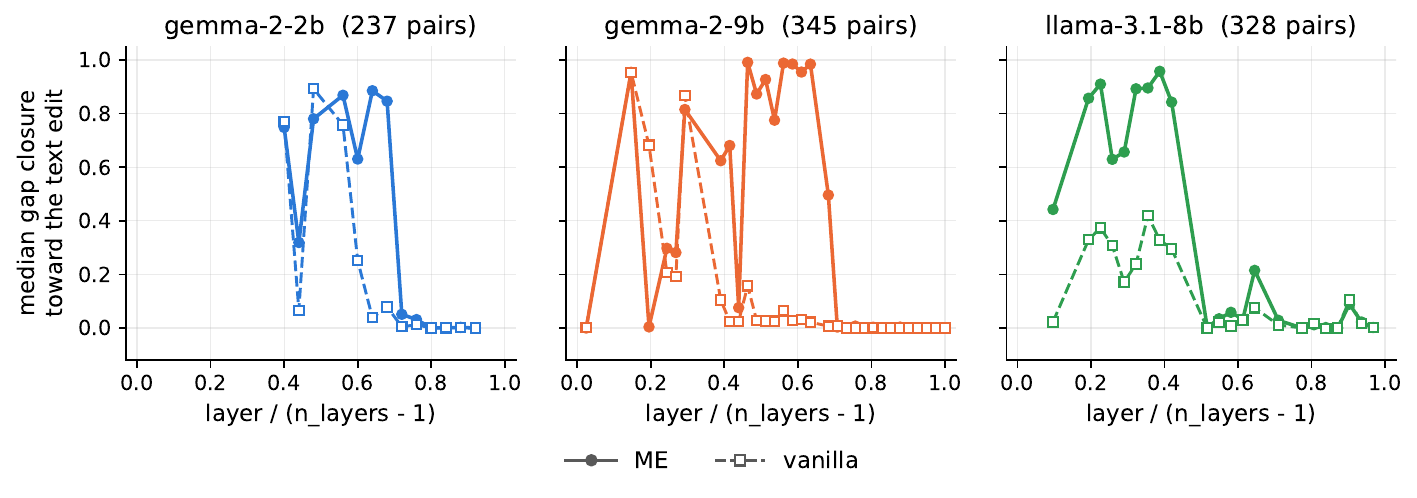}
    \caption{{\textbf{Steering across depth, comparing ME to vanilla selection.} On cases where vanilla selection finds distinct features as source and target and disagrees with ME, we see the ME features typically steer better. This is more pronounced in later layers for the Gemma models and is true across depth for Llama-3.1-8B.}}
    \vspace{-1em}
    \label{fig:sel_gc}
\end{figure}
\subsection{ME features are causal}
\label{subsec:steering_me_result}
\begin{figure}
    \centering
    \includegraphics[width=1.0\linewidth]{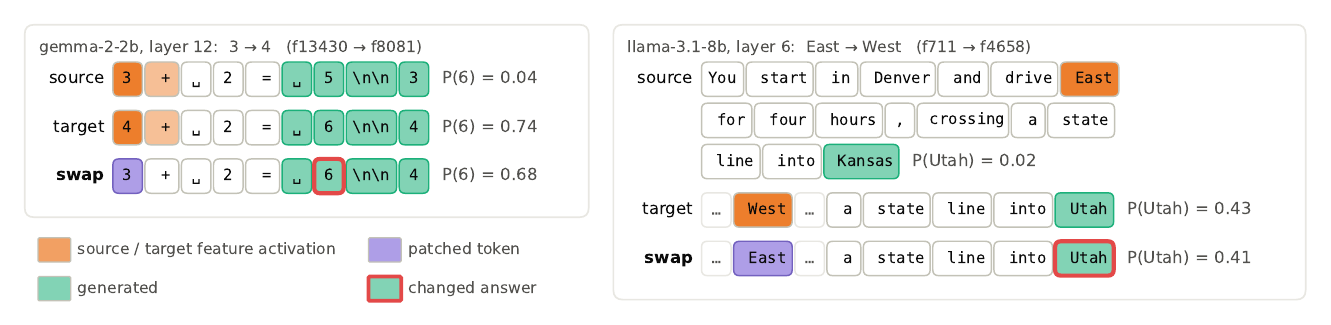}
    \caption{\textbf{Hand-picked examples of intervention experiments.} We show a pair of features for digits and compass directions. The top line for each pair is the source prompt, where the source feature is active on tokens highlighted orange. The middle shows the target prompt, which is what the intervention aims to steer towards, with the target feature activations indicated by orange. The third row shows in purple the single token which is intervened on, swapping the source feature for the target feature. Tokens generated by the model after being fed the prompt are highlighted green. In both examples, a key token is used to identify if the intervention achieved its goal (red outline), and its logit probability is shown on the right of each generation. See Figure~\ref{fig:steering_exampels_appendix} for more examples.}
    \vspace{-1em}
    \label{fig:steer_examples}
\end{figure}

This section tests whether ME features play a causal role in model computation.
We intervene by replacing an active feature with another member of its ME clique and measure whether the model's downstream prediction shifts toward the value represented by the replacement feature (Figure~\ref{fig:steer_examples}). 

To highlight the added value of considering feature interactions in selecting steering vectors, we compare source-target pairs found in ME cliques against pairs of features found using standard activation-based selection (\textit{vanilla}, Appendix~\ref{app:steering}). 
The vanilla selected source-target pairs fall into one of three cases: the vanilla rule returns the same source-target pair as the ME-based approach (71\%), it returns the \emph{same} feature for source and target (4\%), making the swap operation trivially null,
or it returns different features from ME without collapsing (25\%).
The latter, which happens in 910 of the pairs in our experiments, is the only case in which comparing the selection methods is meaningful.

We present the results of the replacement intervention for this case in Figure~\ref{fig:sel_gc}. The vanilla and ME-based rules are compared at every layer of three models, and the results are pooled across cliques. ME selection outperforms vanilla selection at nearly every layer in all three models, and past the middle layers in Gemma models ME beats vanilla everywhere. In Llama-3.1-8B, the gap is pronounced in early layers and, beyond the middle layers, both methods stop steering.
We leave a focused investigation into steering with low-purity cliques for future work (Appendix~\ref{app:steering}). 


\paragraph{How vanilla selection can fail.}
We analyze some of the cases where vanilla feature selection identifies two distinct features, yet the swap intervention on this pair of features does not steer the output as effectively as the corresponding ME pair. Figure~\ref{fig:lang_me_vs_vanilla} showcases two examples in which the vanilla selection fails. In the first example, the feature selected by the vanilla method is sparsely active, leading to a limited steering effect which possibly explains the weaker gap closure. In the second example, the feature the method selects is active on more tokens than the ME feature, yet fails to steer where the ME feature does, indicating that intervention magnitude alone cannot explain the effectiveness of steering with ME features.

\section{Conclusion and Discussion}
\label{sec:discussion}

Our results suggest that feature co-activation graphs contain meaningful structure beyond the properties of individual SAE features.
We focus on one underexplored relationship, mutual exclusivity: groups of features that occur in similar contexts but suppress one another.
We show that these groups are semantically coherent, geometrically structured, and causally involved in model computation.

We interpret an ME clique as a \emph{type} that can take different \emph{values}, represented by the clique's members.
This view is supported by their semantic and geometric structure: features within cliques have more similar descriptions and higher token purity than controls. 
Larger cliques are more readily described by a single concept, and recurring examples include digits, pronouns, months, and geographic directions.
ME features within cliques have highly similar decoder directions, placing alternative values within a narrow cone.
At the same time, the vector differences between these directions are meaningful: for ordered concepts, the first principal component strongly tracks the semantic ordering of the values.
Thus, a clique appears to capture not only that a set of features belongs to the same type, but also relationships among the possible values of that type. 

Our interventions further suggest that these structures correspond to consequential choices in model computation.
Replacing an active feature with another member of its ME clique can move downstream predictions toward those produced when the corresponding value is actually present in the input.

More broadly, these findings motivate treating the relationships among features as an object in their own right.
SAE features need not be understood only as a dictionary of individually meaningful directions; the graph of how those directions interact may reveal higher-level variables, their possible values, and when choices among them become causally relevant.
Mutual exclusivity is only one such relationship.
Systematically studying the broader ``grammar'' of feature interactions may therefore provide a path from interpreting isolated representations toward understanding how they are organized into computation.



\subsection*{AI use statement}
In this work, we used generative AI tools for designing and providing feedback on experiments and to implement methods. Additionally, we used generative AI tools to support data analysis and creating figures. AI was used extensively to create and edit software code. AI assisted with drafting parts of the research paper, but no AI generated text was directly used in the main body of the paper. We also used generative AI to supplement relevant literature. 

\subsection*{Ethics statement}
This work studies the structure of representations in language models using publicly available models, sparse autoencoders, and text data. 
Understanding these representations may support model auditing and more precise control of model behavior. 
However, the same intervention methods could also be used to alter model outputs for harmful purposes. 
Our experiments investigate controlled substitutions between represented concepts; they do not establish the safety or reliability of these interventions in deployment. 
Feature interpretations derived from corpus examples and automated judgments may also reflect biases in the underlying data and models.

\subsection*{Reproducibility statement}
We describe the construction of feature co-activation graphs, the selection of mutually exclusive pairs and cliques, and the feature-substitution intervention in Section~\ref{sec:method}.
Appendix~\ref{app:setup} documents the models, SAE architectures, data source, feature-filtering criteria, and graph-fitting procedure.
Appendix~\ref{app:me} specifies the scoring and threshold selection procedures, Appendix~\ref{app:prompt} provides the LLM interpretation prompt, and Appendix~\ref{app:steering} describes the steering baselines.
The experiments use publicly available models and SAE checkpoints.
Code is available at \url{https://github.com/cmcnamee-crisp/sae-coactivation-graphs}. 

\subsubsection*{Acknowledgments}
This work has been made possible in part by a gift from the Chan Zuckerberg Initiative Foundation to establish the Kempner Institute for the Study of Natural and Artificial Intelligence at Harvard University.
G.G. acknowledges the financial support of the National Science Foundation under Cooperative Agreement PHY-2019786 (NSF AI Institute for Artificial Intelligence and Fundamental Interactions, http://iaifi.org/).

\bibliography{references}
\bibliographystyle{iclr2027_conference}

\appendix
\section{Selecting mutually exclusive features}\label{app:me}

We select ME pairs in two steps: we put coupling strength and neighborhood similarity on a common scale (\ref{app:me:zscore}), then choose a threshold on their combined score by comparing against a null graph (\ref{app:me:threshold}). Both steps are carried out independently for each (model, layer, $\lambda$) combination.

\subsection{Rank-based z-scoring}\label{app:me:zscore}

Coupling strength and neighborhood similarity live on different scales, so we standardize them before combining. 
We use a rank-based $z$-score instead of the usual $(x-\mu)/\sigma$, because negative couplings have a heavy-tailed distribution and neighborhood similarity is bounded in $[0,1]$. 
Neither is well summarized by its mean and variance.

For a variable $x$, let $\hat F_x$ be its empirical cumulative distribution function (CDF) over all candidate pairs, i.e.\ the normalized rank of each observed value, and let $\Phi$ be the standard normal CDF. The rank-based $z$-score is
\begin{equation}
    z_x = \Phi^{-1}\big(\hat F_x(x)\big).
\end{equation}
By construction, $z_x$ follows a standard normal distribution (mean $0$, variance $1$) and preserves the ordering of $x$.

We apply this transformation to two quantities:
\begin{itemize}
    \item \textbf{Coupling strength} $z_c$, computed from $-\Jij$ over pairs with $\Jij < 0$. The sign is flipped so that larger values mean stronger mutual exclusion.
    \item \textbf{Neighborhood similarity} $z_n$, computed from $\cos(J_i^+, J_j^+)$.
\end{itemize}
The combined score $s_{ij} = z_c + z_n$ is high only for pairs that are both strongly anti-coupled and share their contexts.

\subsection{Choosing the threshold \texorpdfstring{$\tau^*$}{tau*}}\label{app:me:threshold}

Because $s_{ij}$ is continuous, there is no natural boundary between ME pairs and the rest. We therefore choose the threshold by controlling the false discovery rate (FDR) against a null model.

\paragraph{Null graph.} We build a null graph $J'$ by randomly permuting the couplings of $J$. This moves existing couplings between pairs without creating new edges. On $J'$ we recompute coupling strength and neighborhood similarity and obtain null scores $s'_{ij} = z'_c + z'_n$.

\paragraph{Threshold.} For a threshold $\tau$, the number of pairs selected in the real graph and the expected number selected by chance are
\begin{equation}
    N_{\text{real}}(\tau) = \big|\{(i,j) : s_{ij} > \tau\}\big|, \qquad
    N_{\text{null}}(\tau) = \big|\{(i,j) : s'_{ij} > \tau\}\big|,
\end{equation}
where $N_{\text{null}}$ is averaged over $3$ independent permutations. We set
\begin{equation}
    \tau^* = \min\left\{\tau \;:\; \frac{N_{\text{null}}(\tau)}{N_{\text{real}}(\tau)} < 0.05 \right\},
\end{equation}
so that at most 5\% of the selected pairs are expected to be false detections. Equivalently, the real graph yields at least $20\times$ as many pairs as the null graph above $\tau^*$.

\subsection{Coupling threshold for comparison pairs}\label{app:me:jstar}

Given the selected ME pairs, we define $j^*$ as the smallest coupling magnitude $|\Jij|$ among them. We use $j^*$ as a matching threshold when we compare ME pairs with strongly coupled pairs.

\section{Additional details of experimental setup}\label{app:setup}
\paragraph{Models and SAEs.}
Table~\ref{tab:saes} summarizes the models and SAEs we use. All SAEs are trained on the residual stream and are available for every layer of their model. They differ in architecture and training protocol:
\begin{itemize}
    \item \textbf{Gemma Scope}~\citep{lieberum2024gemma} (Gemma-2-2B/9B): JumpReLU SAEs with a learned per-feature threshold. Decoder vectors have exactly unit norm.
    \item \textbf{Llama Scope}~\citep{he2024llama} (Llama-3.1-8B): trained as TopK SAEs ($k=50$) and released as JumpReLU SAEs with a single global threshold. Decoder vectors are not normalized, and their norms grow with depth.
    \item \textbf{GPT-2 Small residual SAEs}~\citep{bloom2024saetrainingcodebase} (GPT-2 Small-res-jb): ReLU SAEs trained with an $\ell_1$ sparsity penalty. Decoder norms are within $10^{-3}$ of $1.0$.
\end{itemize}

\begin{table}[ht]
  \centering
  \caption{Models and SAEs used in this work.}
  \label{tab:saes}
  \small
  \begin{tabular}{llcccc}
    \toprule
    Model & SAE & Architecture & $d_{\text{model}}$ & Width $N$ & Expansion \\
    \midrule
    GPT-2 Small   & \texttt{GPT-2 Small-res-jb} & ReLU ($\ell_1$)     & 768  & 24{,}576 & $32\times$ \\
    Gemma-2-2B    & Gemma Scope               & JumpReLU            & 2304 & 16{,}384 & $7.1\times$ \\
    Gemma-2-9B    & Gemma Scope               & JumpReLU            & 3584 & 16{,}384 & $4.6\times$ \\
    Llama-3.1-8B  & Llama Scope               & TopK $\to$ JumpReLU & 4096 & 32{,}768 & $8\times$ \\
    \bottomrule
  \end{tabular}
\end{table}

\paragraph{Data.}
We collect SAE activations on $T = 2$M tokens from the Pile~\citep{gao2020pile}. The same tokens are used to fit the co-activation graphs of every model and layer.

\paragraph{Alive features.}
We call a feature \emph{alive} if its firing rate lies between $3\cdot 10^{-4}$ and $0.99$. The lower bound corresponds to roughly $600$ activations over our corpus and removes extremely rare features, whose couplings cannot be estimated reliably. The upper bound removes features that are active on almost every token. Features outside this range are excluded from the co-activation graph and from all subsequent analyses.

\paragraph{Fitting the Ising Model}
To fit the Ising model, we collect SAE feature activations over $T$ tokens, obtaining $\{\mathbf{s}^t\}_{t=1}^T$. We restrict our analysis to alive features. For each feature, we perform $\ell_1$-regularized logistic regression, depending on all other features. The couplings, up to a positive factor, for feature $i$ are given by

\begin{equation}
  (\hat h_i, \hat J_{i}) \;=\; \operatorname*{arg\,min}_{h,\, J_{i}}
  \sum_{t=1}^{T} \log\!\Big(1+\exp\big(-s_i^t(h + \textstyle\sum_{j\ne i} J_{ij}\,s_j^t)\big)\Big)
  \;+\; \lambda_i \sum_{j \ne i} \mathrm{sd}_j\,|J_{ij}|
  \label{eq:pseudolikelihood-obj}
\end{equation}
where ${\rm sd}_j = \sqrt{p_j(1-p_j)}$ for the empirical firing rate $p_j$ of feature $j$. Note that the regularization coefficient depends on the feature. This is because firing rate varies highly between features. Suppressing all couplings independently of firing rate creates the same evidence threshold for each feature's coupling. This leads to rare features having far fewer couplings, simply because the number of tokens they fire on are fewer. To account for this, the regularization strength for each feature is  
\begin{equation}
\lambda_i = \lambda \frac{{\rm sd}_i}{\tilde{\rm sd}}
\end{equation}
where $\tilde{\rm sd}$ is the median standard deviation across all features. A rarer feature has a weaker regularization.

After fitting couplings independently we must symmetrize $J$. We do this by taking the mean of two couplings $\hat \Jij$ and $\hat J_{ji}$, under the condition that $\hat \Jij\neq 0$ and $\hat J_{ji} \neq 0$. This is to ensure a coupling is only created where both independent fits select for it. $\Jij = 0$ if and only if $i$ and $j$ are conditionally independent given all other features~\citep{besag1974spatial}.


We fit co-activation graphs with five regularization strengths, $\lambda \in \{1.6\cdot 10^{-4}, 2.5\cdot 10^{-4}, 4\cdot 10^{-4}, 6.3\cdot 10^{-4}, 10^{-3}\}$, and find no qualitative differences in the graph statistics we report (Appendix~\ref{app:graphstats}). To narrow the scope, all results in the main text use $\lambda = 4\cdot 10^{-4}$.


\section{Properties of co-activation graphs}\label{app:graphstats}
\begin{figure}[ht]
    \centering
    \includegraphics[width=0.98\linewidth]{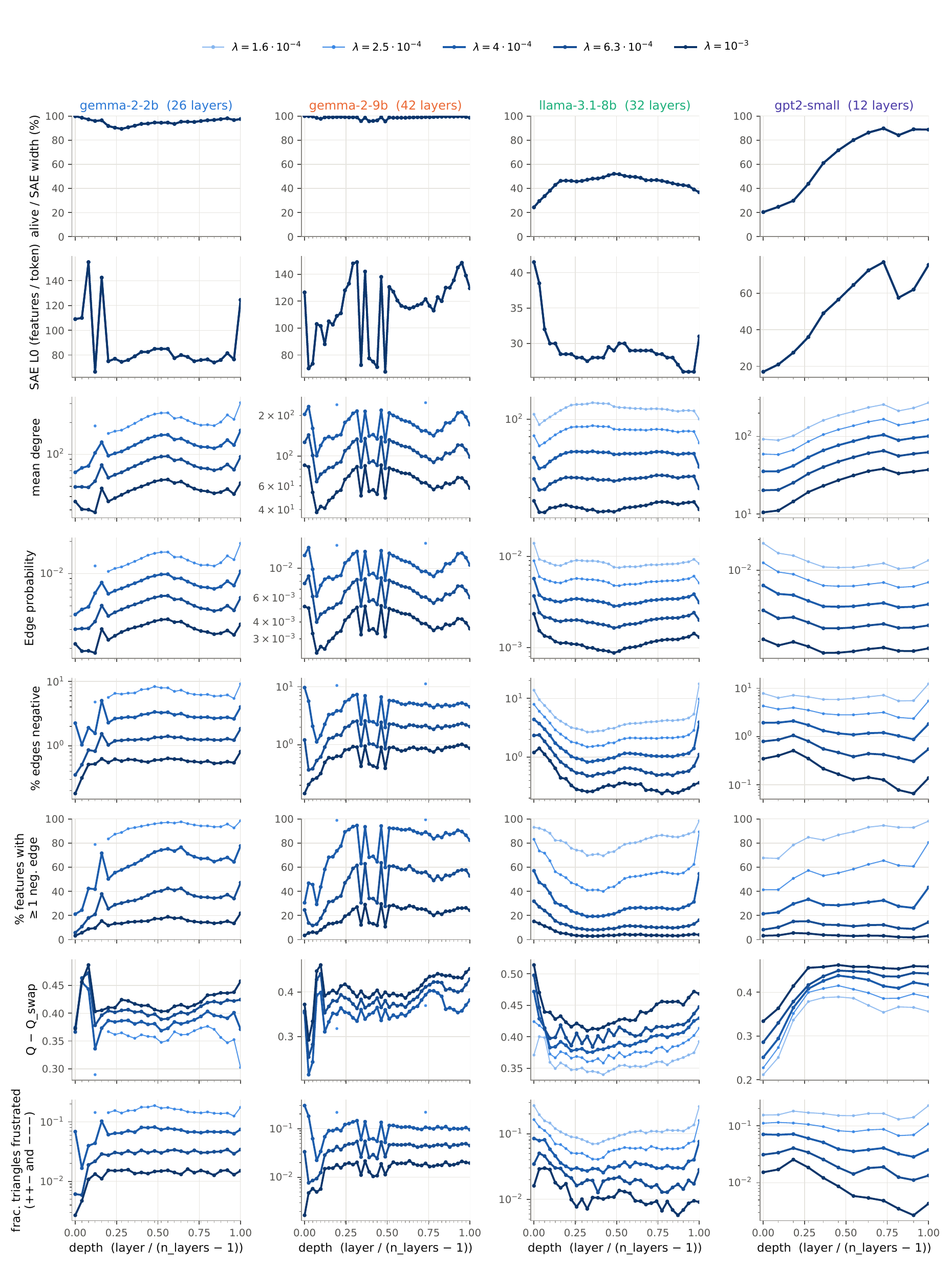}
    \caption{\textbf{Summary of graph statistics across layers.} Each row of panels reports a different graph statistic, and each column a different model among the four studied in this work. In each panel, the solid lines of different blue shades represent the values of the statistic as a function of layer depth under different regularization strength $\lambda$. The first two statistics, measuring the graph size and SAE sparsity, are not influenced by $\lambda$. In the remaining ones, $\lambda$ mainly changes the magnitude, preserving the trend across layers. }
    \label{fig:ising_lambda_sweep}
\end{figure}

We fit the Ising model under different choices of the regularization coefficient $\lambda$ for all models and all layers considered in our studies. Figure~\ref{fig:ising_lambda_sweep} reports how various graph statistics change with $\lambda$. The figure is a grid of plots. Each row reports one of the following graph statistics:
\begin{itemize}
    \item \textbf{alive/width:} fraction of alive features over total number of features (SAE) width.
    \item \textbf{SAE L0:} the number of SAE features that are active per token, averaged over tokens. 
    \item \textbf{Graph degree:} average number of edges per node in the graph
    \item \textbf{Edge probability:} total number of edges divided by maximum possible edges, $\frac{N(N-1)}{2}$ where $N$ is the number of features. 
    \item \textbf{\%neg: } fraction of negative edges
    \item \textbf{\%nodes$^-$:} number of nodes with at least one negative edge
    \item \textbf{$Q-Q_{\text{swap}}$}: graph modularity over a degree-preserving random graph.
    \item \textbf{\%frustrated-triangles:} fraction of triangles in the graph whose edges have either (+ + -) or (- - -) signs. 
\end{itemize}
Below we discuss in detail the observed behavior.
\paragraph{Stability of the Ising model across choices of $\lambda$} 
The main effect of $\lambda$ over all the statistics is a change in magnitude, but the trend across layer remains qualitatively the same. This justifies our usage of $\lambda$ as a normalization on the graph sparsity and indicates that our results should stand for any reasonable choice of $\lambda$.



\begin{figure}[ht]
    \centering
    \includegraphics[width=0.75\linewidth]{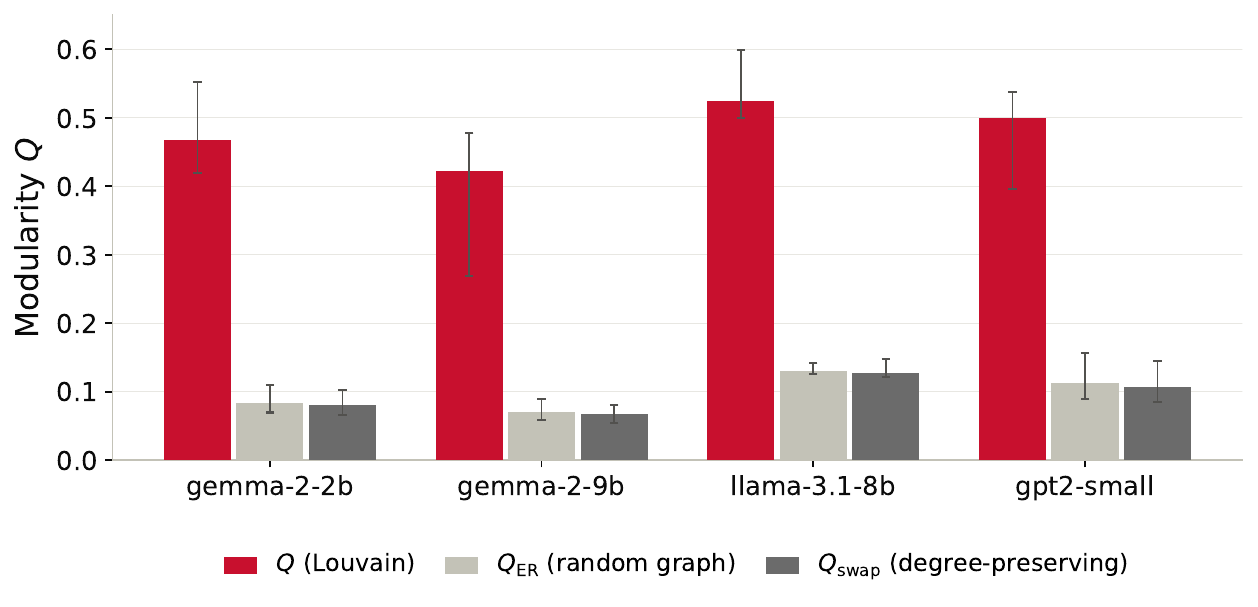}
    \caption{\textbf{Summary of modularity degree across models.} We compute the maximum modularity computed from 5 Louvain partitions of all the co-activation graphs studied in this work and report its average value for each model. We compare the observed value ($Q$) with two baselines, obtained by computing (1) the Erd\H{o}s-R\'enyi graph ($Q_{\rm ER}$), and (2) a degree-preserving random graph ($Q_{\rm swap}$).}
    \label{fig:modularity_bars}
\end{figure}

\paragraph{Size and sparsity.}
Of the 16k, 24k, and 32k features across models, $95 \% - 99 \%$ of total features are alive for the Gemma-2 models, with between $45 \% - 64 \%$ for Llama and gpt-2-small. 
Even in the sparsest graphs, we encounter very few isolated features, with the giant connected component comprising over $90 \%$ of active features. There are no isolated features at our chosen regularization strength.
The average degree per feature varies across model. For $\lambda=4\cdot 10^{-4}$, it peaks in Gemma-2-9B with each feature having an average of around 170 edges. Llama-3.1-8B, on the other hand, has only around 50 edges per feature. This is likely because llama's SAEs are far sparser, only using $29$ features/token on average compared to Gemma-2-9B's $114$. This means there are fewer opportunities for a pair of features to couple together, since on average they co-fire less often.
These graphs are sparse, with edge probability ranging from $0.3\%$ to $1\%$. 
\paragraph{Community structure.}
A common trait of these graphs is their strong community structure. We measure modularity across 5 Louvain partitions over the positive subgraph, and take the maximum resulting in $Q$. As a reference, we generate a random graph with the same degree distribution and compute modularity the same way. This is $Q_{swap}$. The difference between these two values quantifies how much more modular these graphs are than random, with large differences resulting from graphs which have communities. These communities have been studied in \cite{bhalla2026do} and have been shown to be related to "concept manifolds." We do not rely on this community structure in this work and instead just point out that these graphs are sparse, yet highly structured. Features for communities and their connections are far from random. 
We also compute the modularity of an Erd\H{o}s-R\'enyi graph of matched size and density. These comparisons are reported in Figure~\ref{fig:modularity_bars}.

\paragraph{Negative couplings are not rare}
In these graphs, positive couplings are far more common than negative. However, a moderate number of features have a negative coupling, showing that suppressive relationships are not rare as a feature property. We do observe suppressive ``hubs'' - features with disproportionally many negative couplings. The top $10\%$ of features by negative coupling count hold $46$-$73\%$ of total negative couplings across models. 


Increasing lambda, we notice that negative couplings are eliminated faster than positive. Stepping $\lambda$ from $4\cdot10^{-4}$ to $10^{-3}$, $34$-$39\%$ of positive edges remain, while only $4-10\%$ of negative edges remain. This shows the estimator prioritizes positive couplings over negative ones. 


\section{Supporting material to characterization of ME pairs}
\label{app:par_me_prevalence}
\begin{figure}[ht]
\centering
\includegraphics[width=0.75\linewidth]{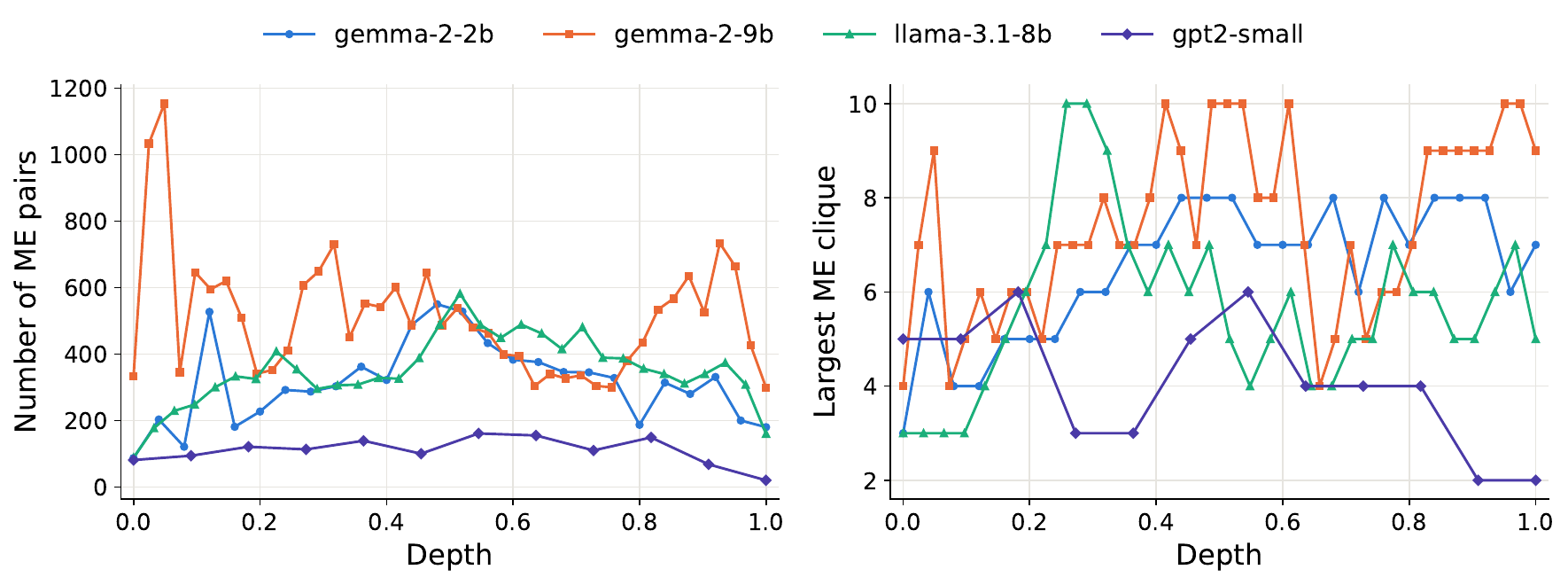}
\caption{\textbf{Summary of discovered ME pairs across models and layers.}}
\label{fig:prevalence}
\end{figure}

\begin{figure}[ht]
    \centering
    \includegraphics[width=1.0\linewidth]{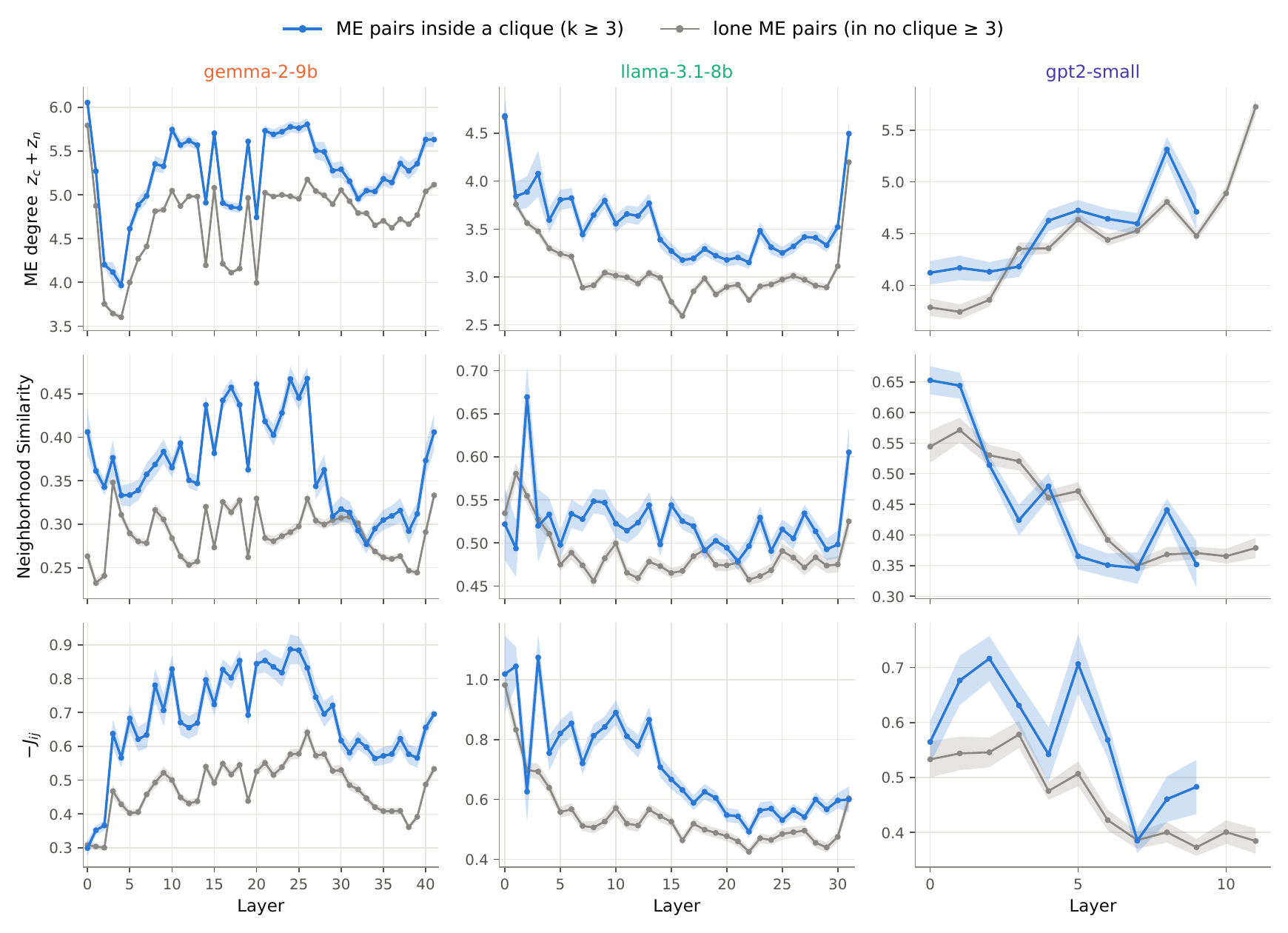}
    \caption{\textbf{Lone ME pairs versus ME pairs in cliques.} We split ME pairs into lone pairs (gray) and pairs that belong to a clique (blue). For Gemma-2-9B, Llama-3.1-8B and GPT-2 Small (columns), we report as a function of layer depth: the mean ME degree $z_c + z_n$ (first row), the mean neighborhood similarity $\cos(J_i^+, J_j^+)$ (second row), the mean coupling strength $-\Jij$ (third row). Pairs in cliques are fewer than lone pairs, but in most layers they have both higher neighborhood similarity and stronger negative couplings, and hence a higher ME degree. The main exception is GPT-2 Small, where lone pairs have higher neighborhood similarity in some layers.}
    \label{fig:me-pairs-vs-cliques}
\end{figure}

Figure~\ref{fig:prevalence} summarizes the number of discovered ME pairs and cliques across models and layers. The number of discovered pairs and cliques in GPT-2 Small is much lower number than other models. Table~\ref{tab:n-across-clique-size} complements the figure reporting the total number of ME pairs across clique size.
\begin{table}[ht]
    \centering
\begin{tabular}{lrrrr}
\toprule
Model & Lone pairs & k = 3 & k = 4 & k $\geq$ 5 \\
\midrule
Gemma-2-2B & 5,648 & 360 & 138 & 156 \\
Gemma-2-9B & 15,439 & 981 & 320 & 305 \\
Llama-3.1-8B & 8,013 & 708 & 123 & 70 \\
GPT-2 Small & 1,137 & 21 & 8 & 10 \\
\bottomrule
\end{tabular}
    \caption{\textbf{Number of ME cliques across sizes.} This breaks down the number of lone pairs and number of cliques of different sizes. The LLM judge was given every lone pair and every maximal clique and returned a verdict for each.}
    \label{tab:n-across-clique-size}
\end{table}
\paragraph{Lone ME pairs versus ME pairs in cliques.} Figure~\ref{fig:me-pairs-vs-cliques} complements the results presented in Figure~\ref{fig:lone_vs_cliques_main} for Gemma-2-2B.

\begin{figure}[ht]
    \centering
    \includegraphics[width=1.0\linewidth]{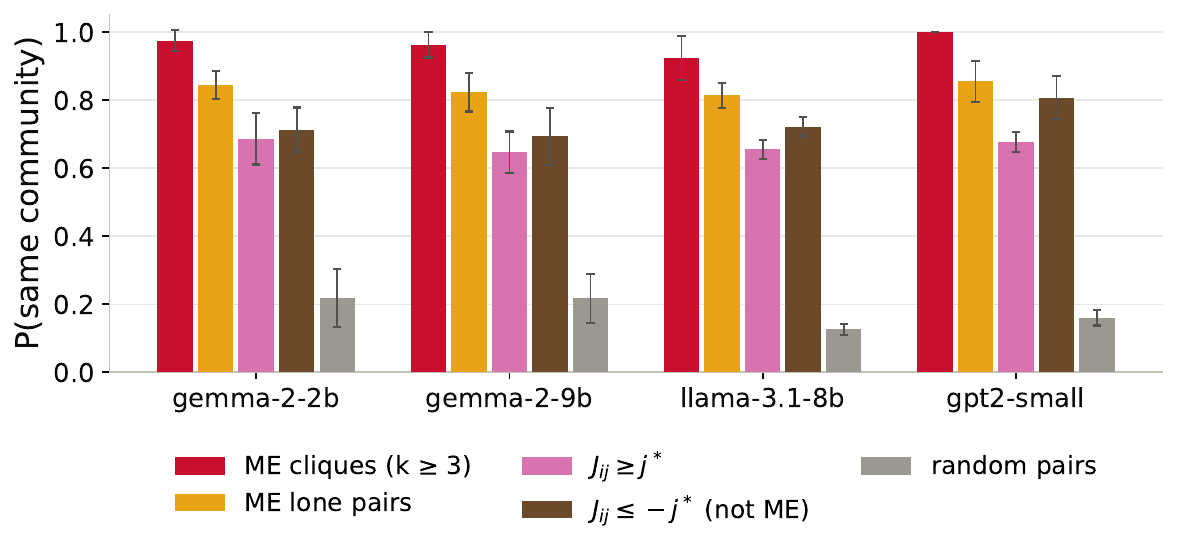}
    \caption{\textbf{ME pairs share communities in the co-activation graph.}
For each model, we report the probability that the two features of a pair belong to the same Louvain community. We compare ME pairs in cliques (red), lone ME pairs (orange), strongly positively coupled pairs (pink), strongly negatively coupled pairs that are not ME (brown), and random pairs (gray). Strongly coupled pairs are those with $|\Jij| \geq j^*$ (Appendix~\ref{app:me}).
ME pairs share a community more often than all baselines, and pairs in cliques more often than lone pairs.}
    \label{fig:same-community}
\end{figure}

\paragraph{ME pairs share communities.}
We use the Louvain partitions computed for the modularity analysis above to measure how often the two features of a pair fall in the same community. ME pairs share a community more often than strongly positively coupled pairs, and pairs within cliques more often than lone pairs (Figure~\ref{fig:same-community}). This is notable because the partition uses only positive edges: ME features are grouped together even though they are not directly connected, whereas positively coupled pairs are. Their co-membership is instead driven by their shared neighbors, the same property we select them on. Together, these results suggest that ME features lie within a common region of the graph, consistent with the view that they sit on the same concept manifold~\citep{bhalla2026do}.

\section{Interpretability of ME features: additional results and details}\label{app:subsec_me_interp}
\begin{figure}
    \centering
    \includegraphics[width=1.0\linewidth]{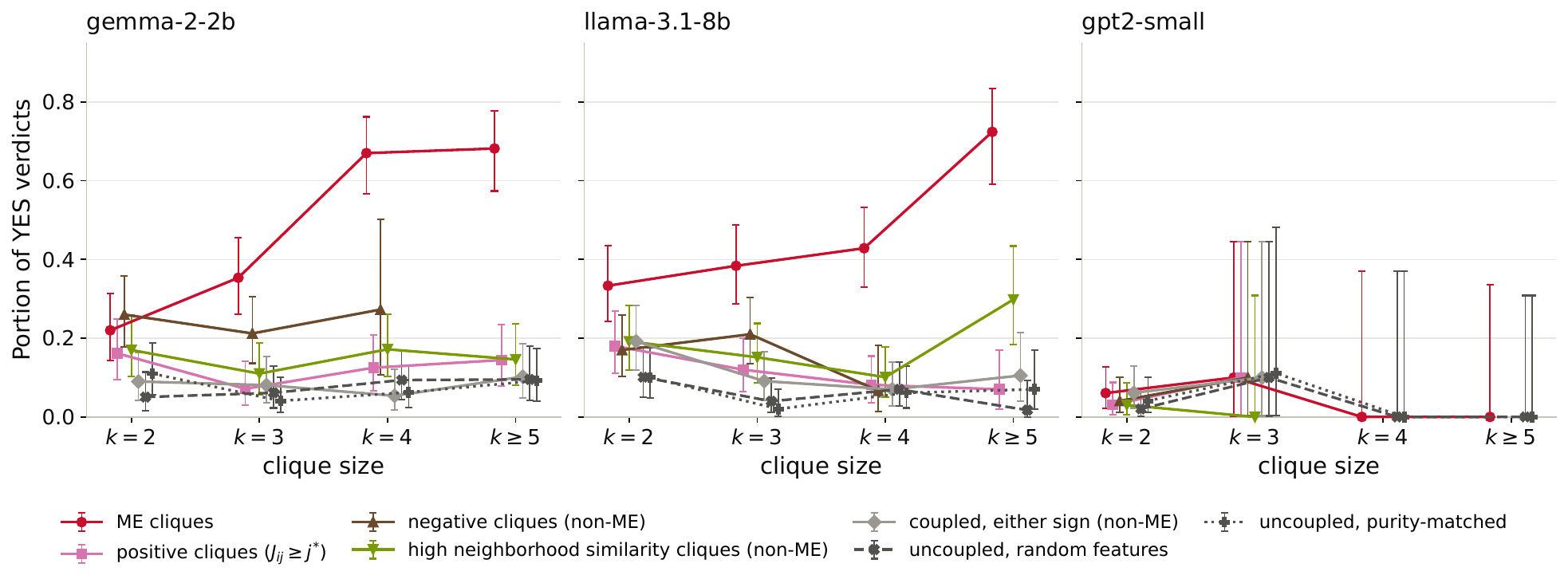}
    \caption{\textbf{Are features in a clique all values of a single type? Other models.} We tested all four models for clique interpretability. For the three larger models, we find ME cliques receive a \texttt{YES} judgment more often the larger the clique size. Comparing to non-ME cliques and uncoupled groups of features, we see ME are the only clique which rise with clique size and is significantly above all other baselines. 
    Like other findings, we see this does not hold for GPT-2 Small. The large error bars for GPT-2 Small result from a small sample size. Negative non-ME cliques are fewer in number and size across all models. This is because larger negative cliques tend to be ME, leaving a small pool for this baseline.}
    \label{fig:yes_panel}
\end{figure}

Figure~\ref{fig:yes_panel} shows how the rate of \texttt{YES} verdicts changes across clique sizes for the three other models.  We see again that ME cliques are the only group which is significantly different from the others tested, suggesting the type-value relation is specific to ME features. 

The baselines we tested against ME are negative cliques of non-ME features, high neighborhood similarity cliques of non-ME features, positive cliques, cliques comprised of couplings with either sign, and uncoupled features. The first two baselines are meant to disentangle the two properties of ME and the results demonstrate that both properties are essential. 

The positive and either sign cliques were found by searching for maximal cliques in the graphs. They are meant to show that groups of features which exhibit other relationships do not have the same description as ME features. The results again show that the type-value relationship is not found in other kinds of cliques. 

The uncoupled features are meant as a random baseline. These are random groups of features with no known relationship according to the graph. The purity-matched features were randomly selected from a pool of SAE features which all have high token-purity, akin to ME features. 

\begin{figure}[ht]
    \centering
    \includegraphics[width=1.0\linewidth]{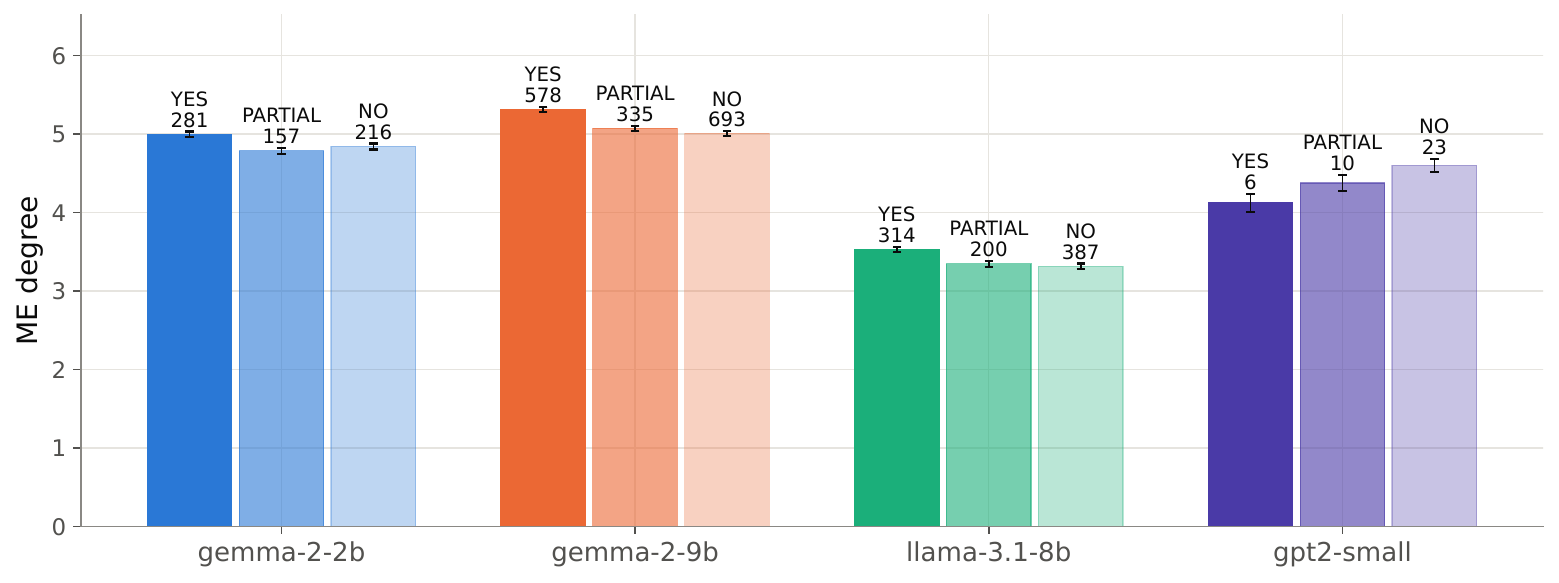}
    \caption{\textbf{Clique ME degree vs. description verdict.} Bars track the average ME degree for cliques across the three different description verdicts. This shows for the larger models that the cliques that offer a clear description have slightly higher ME degree.}
    \label{fig:verdict-vs-quality}
\end{figure}

Figure~\ref{fig:verdict-vs-quality} shows how the average ME degree of clique pairs varies conditioned on the description verdict output by the LLM judge used to score the clique-level description.  

\paragraph{Selecting low-purity cliques}
We selected five low-purity cliques to showcase how top activating tokens can sometimes fail to reveal the identity of features. Furthermore, the descriptions we provide by contrasting the context of each member of the cliques offer a more detailed description of what each of these features corresponds to. We selected these examples by first filtering for all cliques of ME features comprised entirely of token-impure features (purity less than $0.5$). On these cliques, we prompted an LLM judge with the firing context of all the members in the clique and asked it to describe the similarities and differences between the features, along with a coherence verdict, as in Figure~\ref{fig:yes_verdict_9b}. This left us with $319$ cliques. 

We then filtered to only consider cliques whose description does not contain any of the top activating tokens of the features in the clique. Even though the features are token-impure, we wanted to look at cases where the top activating tokens reveal little to no information about the identity of the features. This left us with $175$ cliques in total. From here, we hand selected cliques based on their descriptions' coherence with the firing contexts and their novelty compared to other cliques we reported. We report five low-purity cliques in Table~\ref{tab:cliques_main} (bottom block). In Table~\ref{tab:cliques_appendix} we have nine low-purity cliques. Broken down by model, they are \textbf{Gemma-2-2B}: sport, verb form, governing preposition; \textbf{Gemma-2-9B}: natural language, sport, scientific field; \textbf{Llama-3.1-8B}: database, programming language, verb form.

\begin{figure}[ht]
    \centering
    \includegraphics[width=1.0\linewidth]{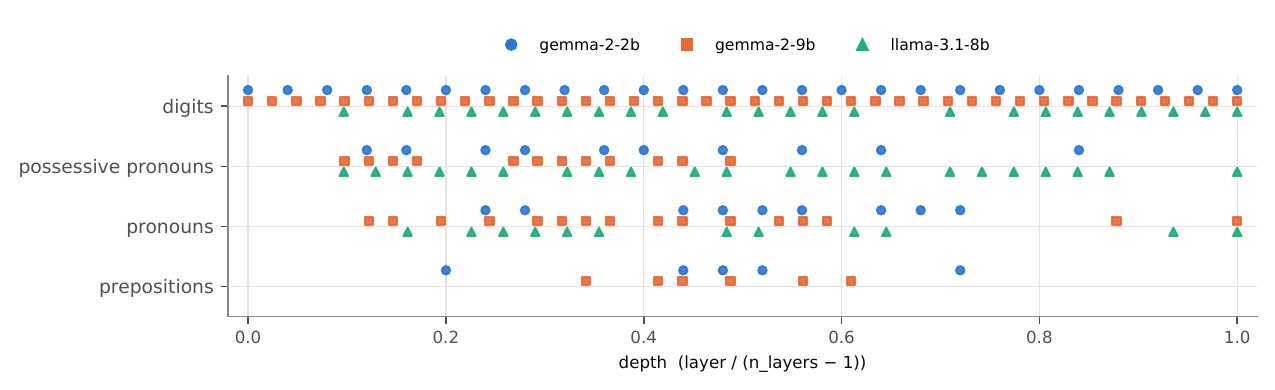}
    \caption{\textbf{Recurrence of ME cliques across layers and models.} We report four ME cliques that recur across layers in the three largest models we test. 
    By far, the most found clique is digits, with recurrence at every layer in both gemma models and $24/32$ layers in Llama-3.1-8B. For GPT-2 Small, we find no cliques which are repeated across layers.}
    \label{fig:recurrence}
\end{figure}

Figure~\ref{fig:recurrence} shows how often some specific ME cliques appear across models and layers for Gemma-2-2B, Gemma-2-9B and Llama-3.1-8B.

\clearpage

\section{LLM judge prompt}\label{app:prompt}
\tcbset{promptbox/.style={%
  breakable, enhanced,
  colback=white, colframe=black!60, boxrule=0.4pt, arc=1pt,
  left=6pt, right=6pt, top=5pt, bottom=5pt,
  fonttitle=\bfseries\small, coltitle=black,
  colbacktitle=black!8, coltitle=black,
  attach boxed title to top left={yshift=-2mm, xshift=8mm},
  boxed title style={boxrule=0.4pt, colframe=black!60, colback=black!8, arc=1pt},
  fontupper=\small,
}}

\makeatletter
\@ifundefined{cliqueLcoldefined}{%
  \newcolumntype{L}[1]{>{\raggedright\arraybackslash}p{#1}}%
  \gdef\cliqueLcoldefined{}%
}{}
\makeatother
 
\begin{tcolorbox}[promptbox, title={Prompt --- per maximal clique}]
You are reading sets of sparse-autoencoder features from a language model. The features in a set
pairwise suppress each other and activate in similar contexts. The hypothesis under test is that
such a set is a \textsc{type} --- a slot that holds exactly one \textsc{value} at a time --- and its
members are the alternative values (the ten digits; the days of the week; singular vs.\ plural; a
set of programming languages).
 
For each member you are given: the SAE feature id, its firing rate, its \textsc{peak tokens} (the
token at the maximum activation in each Neuronpedia exemplar, counted across exemplars, with the
share of exemplars), an auto-interp \textsc{explanation} written by another model, and the top
\textsc{output} tokens it promotes. Peak tokens are the more trustworthy signal; explanations are
often generic (``numerical data'').
 
Two labelled examples, in the format you will see and the format you must answer in.
 
\medskip
\noindent\textbf{Example 1 (\texttt{ex\_YES}), layer 8, $k=7$}
 
\vspace{2pt}
\renewcommand{\arraystretch}{1.15}
\noindent\begin{tabular}{@{}L{0.07\linewidth}L{0.09\linewidth}L{0.27\linewidth}L{0.29\linewidth}L{0.16\linewidth}@{}}
\toprule
\textbf{feature} & \textbf{rate} & \textbf{peak tokens (share)} & \textbf{explanation} & \textbf{top output} \\
\midrule
5362 & 1.76e-03 & \texttt{ his} 0.82, \texttt{ His} 0.05, \texttt{is} 0.02 & the possessive pronoun ``his'' & \texttt{/her} \texttt{ own} \\
5601 & 1.03e-03 & \texttt{ its} 0.89, \texttt{ Its} 0.04 & phrases emphasizing ownership or possession & \texttt{ own} \texttt{\_own} \\
10189 & 1.72e-03 & \texttt{ their} 0.93, \texttt{ su} 0.02 & the possessive pronoun ``their.'' & \texttt{ themselves} \texttt{ own} \\
22121 & 1.94e-03 & \texttt{ your} 0.75, \texttt{Your} 0.07, \texttt{ Your} 0.05 & the word ``your'' in various contexts & \texttt{SELF} \\
24331 & 1.33e-03 & \texttt{ her} 0.89, \texttt{ Her} 0.02 & references to female subjects and their roles & \texttt{/her} \texttt{ own} \\
24671 & 1.27e-03 & \texttt{ my} 0.89, \texttt{ may} 0.02 & possessive terms indicating ownership & \texttt{SELF} \\
25487 & 1.54e-03 & \texttt{ our} 0.85, \texttt{ OUR} 0.02, \texttt{ Our} 0.02 & references to collective identity or community ownership & \texttt{ own} \\
\bottomrule
\end{tabular}
 
\vspace{4pt}
\begin{raggedright}
\noindent\textit{Answer row:} \texttt{id}=\texttt{ex\_YES}, \texttt{layer}=8, \texttt{k}=7,
\texttt{proposed type}=``possessive determiner (his/her/its/their/your/my/our)'',
\texttt{mutually exclusive?}=\textsc{yes},
\texttt{distinct/duplicates}=``7 distinct, 0 duplicates'',
\texttt{evidence}=``each member peaks $>0.75$ on one possessive; a noun phrase takes one determiner'',
\texttt{confidence}=high.
\end{raggedright}
 
\medskip
\noindent\textbf{Example 2 (\texttt{ex\_NO}), layer 5, $k=5$}
 
\vspace{2pt}
\noindent\begin{tabular}{@{}L{0.07\linewidth}L{0.09\linewidth}L{0.27\linewidth}L{0.29\linewidth}L{0.16\linewidth}@{}}
\toprule
\textbf{feature} & \textbf{rate} & \textbf{peak tokens (share)} & \textbf{explanation} & \textbf{top output} \\
\midrule
7858 & 1.34e-03 & \texttt{ winner} 0.12, \texttt{ winners} 0.09, \texttt{ submissions} 0.07, \texttt{ win} 0.05 & text related to contests and competitions & \texttt{ submissions} \texttt{ prizes} \\
12666 & 2.71e-04 & \texttt{ number} 0.70, \texttt{\.{C}} 0.03, \texttt{\v{l}} 0.02 & numerical quantities or counts & \texttt{number} \texttt{ of} \\
14289 & 2.23e-04 & \texttt{ circulation} 0.19, \texttt{ circ} 0.11, \texttt{ circulate} 0.08 & terms related to the circulation of fluids or objects & \texttt{ circulation} \\
22477 & 3.78e-03 & \texttt{\c{L}} 0.70, \texttt{-} 0.02, \texttt{,} 0.01 & words related to political figures and their actions & (byte-level artefact tokens) \\
23553 & 6.69e-03 & \texttt{ is} 0.27, \texttt{ has} 0.12, \texttt{ was} 0.06, \texttt{ have} 0.05 & phrases discussing actions, decisions, or events & \texttt{ nevertheless} \\
\bottomrule
\end{tabular}
 
\vspace{4pt}
\begin{raggedright}
\noindent\textit{Answer row:} \texttt{id}=\texttt{ex\_NO}, \texttt{layer}=5, \texttt{k}=5,
\texttt{proposed type}=``unrelated: contest / number / circulation / byte token / auxiliary verb'',
\texttt{mutually exclusive?}=\textsc{no},
\texttt{distinct/duplicates}=``5 distinct but not values of one slot'',
\texttt{evidence}=``peaks are unrelated content words plus a formatting byte; no shared slot'',
\texttt{confidence}=high.
\end{raggedright}
 
\medskip
For every set below, fill one row of a table with these columns, in order: \texttt{id},
\texttt{layer}, \texttt{k}, \texttt{proposed type} (3--6 words),
\texttt{values look mutually exclusive?}, \texttt{distinct values / duplicates}, \texttt{evidence},
\texttt{confidence}.
 
\begin{itemize}\setlength{\itemsep}{2pt}
\item \texttt{id}: copy the set's id exactly.
\item \texttt{proposed type}: what slot the members are values of, in your words.
\item \texttt{values look mutually exclusive?}: \textsc{yes} if the members read as alternative
  values of one slot (one would not expect two of them on the same token); \textsc{partial} if
  most do but some members are of a different kind; \textsc{no} if the members look like a
  co-firing bundle, a generic/junk set, or unrelated. For a set of two ($k=2$) the question is the
  same: do the two read as two values of one slot?
\item \texttt{distinct values / duplicates}: how many members are clearly distinct values, how
  many look like near-duplicates of another member (same peak token), e.g.,\ ``9 distinct,
  1 duplicate of 2302''.
\item \texttt{evidence}: the peak tokens that carry the reading, briefly.
\item \texttt{confidence}: high / medium / low.
\end{itemize}
 
Do not speculate beyond the tokens shown. If the peak tokens are whitespace or formatting, say so
and mark the set \textsc{no} or \textsc{partial}. Do not invent members or ids. Output the header
row once, then one row per set, and nothing else --- no text before or after the table.
 
\medskip
\noindent\textbf{Sets.} \texttt{<sets>} \textit{(the clique's feature sets are substituted here, each formatted like the two worked examples above)}
 
\end{tcolorbox}

\section{Extended Table of representative ME Cliques}\label{app:extended_table}

\makeatletter
\@ifundefined{cliqueLcoldefined}{%
  \newcolumntype{L}[1]{>{\raggedright\arraybackslash}p{#1}}%
  \gdef\cliqueLcoldefined{}%
}{}
\makeatother
\begingroup
\small\setlength{\tabcolsep}{5pt}\renewcommand{\arraystretch}{1.}
\begin{longtable}{@{}L{0.16\linewidth}L{0.25\linewidth}L{0.25\linewidth}L{0.25\linewidth}@{}}
\caption{More examples of ME cliques across models. Same conventions as Table~\ref{tab:cliques_main}. GPT-2 Small yields few cliques the LLM judges as a single attribute. Those it does are shown.}\label{tab:cliques_appendix} \\
\toprule
\textbf{Model/Layer} & \textbf{Feature Ids} & \textbf{Top activating tokens} & \textbf{Clique description} \\
\midrule
\endfirsthead
\multicolumn{4}{l}{\textit{Table~\ref{tab:cliques_appendix} continued from previous page}} \\
\toprule
\textbf{Model/Layer} & \textbf{Feature Ids} & \textbf{Top activating tokens} & \textbf{Clique description} \\
\midrule
\endhead
\midrule \multicolumn{4}{r}{\textit{continued on next page}} \\
\endfoot
\bottomrule
\endlastfoot
Gemma-2-2B/12 & 10229, 13430, 8081, 1185, 1889, 5327, 9331, 6594 & \texttt{1}, \texttt{3}, \texttt{4}, \texttt{5}, \texttt{6}, \texttt{8}, \texttt{9}, \texttt{7} & numerical values (0-9) \\
\addlinespace
Gemma-2-2B/3 & 3925, 9763, 12722, 7421 & \texttt{June}, \texttt{April}, \texttt{October}, \texttt{March} & month names \\
\addlinespace
Gemma-2-2B/11 & 972, 4467, 8940, 5306 & \texttt{I}, \texttt{He}, \texttt{They}, \texttt{We} & personal pronouns \\
\addlinespace
Gemma-2-2B/12 & 1861, 6910, 787, 5679, 11480, 1032 & \texttt{its}, \texttt{their}, \texttt{your}, \texttt{My}, \texttt{his}, \texttt{our} & possessive pronouns (my/your/our/their) \\
\addlinespace
Gemma-2-2B/12 & 2230, 8655, 1846 & \texttt{in}, \texttt{at}, \texttt{on} & prepositions \\
\addlinespace
Gemma-2-2B/13 & 3177, 6192, 14063 & \texttt{that}, \texttt{who}, \texttt{which} & pronouns and questions \\
\addlinespace
Gemma-2-2B/17 & 10364, 11887, 12591 & \texttt{can}, \texttt{could}, \texttt{may} & modal verbs \\
\addlinespace
Gemma-2-2B/18 & 9704, 11925, 1418 & \texttt{was}, \texttt{is}, \texttt{be} & auxiliary verbs \\
\addlinespace
Gemma-2-2B/11 & 2904, 11814, 3482 & \texttt{make}, \texttt{take}, \texttt{give} & verbs related to making, giving, taking \\
\addlinespace
Gemma-2-2B/15 & 12979, 15324, 7136 & \texttt{run}, \texttt{yards}, \texttt{goals} & sports performance statistics \\
\addlinespace
Gemma-2-2B/21 & 86, 11591, 12816 & \texttt{c}, \texttt{G}, \texttt{C} & nucleotide sequences \\
\addlinespace
Gemma-2-2B/15 & 4397, 7136, 15324 & \texttt{rebounds goals yards} & sport (basketball\slash soccer\slash football) \\
\addlinespace
Gemma-2-2B/14 & 3233, 10455, 13601 & \texttt{makes describe showed} & verb form (present\slash bare\slash past) \\
\addlinespace
Gemma-2-2B/0 & 8677, 8837, 15745 & \texttt{a the a} & governing preposition (for\slash to\slash from) \\
\addlinespace
Gemma-2-9B/21 & 2498, 4513, 6079, 4328, 14292, 15373, 4170, 6201, 2453, 12529 & \texttt{3}, \texttt{2}, \texttt{0}, \texttt{9}, \texttt{1}, \texttt{8}, \texttt{4}, \texttt{6}, \texttt{5}, \texttt{7} & numerical digits \\
\addlinespace
Gemma-2-9B/15 & 13399, 4933, 16019, 6934, 8159, 10857 & \texttt{I}, \texttt{it}, \texttt{She}, \texttt{He}, \texttt{We}, \texttt{They} & pronouns of various persons \\
\addlinespace
Gemma-2-9B/18 & 8413, 14050, 525, 13516, 1584, 3856, 5818 & \texttt{its}, \texttt{her}, \texttt{our}, \texttt{Your}, \texttt{his}, \texttt{My}, \texttt{their} & possessive pronouns \\
\addlinespace
Gemma-2-9B/24 & 10091, 12147, 11385 & \texttt{that}, \texttt{who}, \texttt{which} & relative pronouns \\
\addlinespace
Gemma-2-9B/36 & 1203, 1964, 1020, 15198 & \texttt{would}, \texttt{will}, \texttt{may}, \texttt{should} & modal verbs \\
\addlinespace
Gemma-2-9B/6 & 14549, 9249, 2497 & \texttt{is}, \texttt{are}, \texttt{was} & auxiliary verbs (is/are/was) \\
\addlinespace
Gemma-2-9B/20 & 11301, 5319, 4815 & \texttt{at}, \texttt{on}, \texttt{in} & prepositions \\
\addlinespace
Gemma-2-9B/17 & 4427, 3759, 532 & \texttt{each}, \texttt{all}, \texttt{every} & inclusivity and universality phrases \\
\addlinespace
Gemma-2-9B/18 & 6073, 4819, 10155 & \texttt{week}, \texttt{month}, \texttt{year} & time units \\
\addlinespace
Gemma-2-9B/15 & 5856, 5309, 9497, 3494 & \texttt{football}, \texttt{basketball}, \texttt{baseball}, \texttt{United} & sports (football/basketball/baseball) \\
\addlinespace
Gemma-2-9B/0 & 3793, 4714, 6817, 7060 & \texttt{purposes}, \texttt{part}, \texttt{respect}, \texttt{the} & references in legal texts \\
\addlinespace
Gemma-2-9B/13 & 303, 3869, 11591 & \texttt{est} \cyr{новая} \texttt{Efficient} & natural language (fr\slash ru\slash de) \\
\addlinespace
Gemma-2-9B/6 & 2436, 8889, 16171 & \texttt{earned doubled Europe} & sport (baseball\slash soccer\slash football) \\
\addlinespace
Gemma-2-9B/2 & 6306, 8981, 13840 & \texttt{route course Figure} & scientific field (chemistry\slash medicine\slash mathematics) \\
\addlinespace
Llama-3.1-8B/6 & 4954, 2843, 13783, 19511, 9094 & \texttt{5}, \texttt{9}, \texttt{7}, \texttt{6}, \texttt{8} & numerical values (digits 0-9) \\
\addlinespace
Llama-3.1-8B/9 & 24305, 11503, 12242, 29889, 14717, 9276, 29752, 22921, 30651, 6294 & \texttt{6}, \texttt{4}, \texttt{8}, \texttt{9}, \texttt{3}, \texttt{5}, \texttt{7}, \texttt{12}, \texttt{10}, \texttt{21} & numerical data (0-9 digits) \\
\addlinespace
Llama-3.1-8B/24 & 13112, 12917, 17569 & \texttt{first}, \texttt{third}, \texttt{second} & ordinal numbers \\
\addlinespace
Llama-3.1-8B/6 & 4658, 711, 14233 & \texttt{West}, \texttt{East}, \texttt{north} & geographic directions (East/West/North) \\
\addlinespace
Llama-3.1-8B/28 & 24195, 30495, 5407, 22957, 27087 & \texttt{would}, \texttt{may}, \texttt{should}, \texttt{could}, \texttt{will} & modal verbs indicating ability or obligation \\
\addlinespace
Llama-3.1-8B/10 & 20354, 6452, 27807 & \texttt{their}, \texttt{his}, \texttt{its} & possessive pronouns \\
\addlinespace
Llama-3.1-8B/11 & 30243, 23208, 11536 & \texttt{that}, \texttt{which}, \texttt{who} & relative pronouns \\
\addlinespace
Llama-3.1-8B/26 & 2425, 17510, 15835 & \texttt{year}, \texttt{day}, \texttt{week} & references to time periods \\
\addlinespace
Llama-3.1-8B/10 & 29843, 12940, 13610 & \texttt{what}, \texttt{how}, \texttt{why} & question words \\
\addlinespace
Llama-3.1-8B/12 & 6454, 18905, 7521 & \texttt{that}, \texttt{this}, \texttt{these} & demonstrative pronouns \\
\addlinespace
Llama-3.1-8B/19 & 20131, 25157, 40, 15840 & \texttt{ns}, \texttt{5}, \texttt{mysql}, \texttt{int} & SQL/database commands \\
\addlinespace
Llama-3.1-8B/16 & 27727, 21531, 21101, 29362 & \textvisiblespace{}, \textvisiblespace{}, \texttt{the}, \textvisiblespace{} & sports-related statistics \\
\addlinespace
Llama-3.1-8B/19 & 40, 15840, 20131, 25157 & \texttt{mysql int ns 5} & database (MySQL\slash MS SQL\slash Oracle\slash Postgres) \\
\addlinespace
Llama-3.1-8B/23 & 6462, 8814, 9214 & \texttt{\_index str ().} & programming language (C++\slash JavaScript\slash Java) \\
\addlinespace
Llama-3.1-8B/21 & 4953, 19149, 23911 & \texttt{use says wrote} & verb form (base\slash 3sg present\slash past) \\
GPT-2 Small/3 & 18979, 8400, 13532 & \texttt{blood}, \texttt{b}, \texttt{protest} & mentions of protests \\
\addlinespace
GPT-2 Small/2 & 23320, 17611, 13674, 18049 & \texttt{windows}, \texttt{frame}, \texttt{\textbackslash{}n}, \texttt{sever} & phrases related to frames or framing \\
\addlinespace
GPT-2 Small/2 & 15980, 7756, 15569, 8156, 13051, 16136 & \texttt{seeds}, \texttt{PL}, \texttt{Ñĭ}, \texttt{of}, \texttt{the}, \texttt{\textbackslash{}n} & acronyms related to organizations \\
\end{longtable}
\endgroup

\begin{table}[t]
\centering
\caption{\textbf{The contexts the token-impure cliques were judged on.} For each member of the five cliques in the lower block of Table~\ref{tab:cliques_main}, two of the contexts in
which that feature is most active, with the firing token in \textbf{bold}. The top activating token alone names nothing: it is the surrounding context that separates the members, which is why these cliques cannot be read off a token list. Contexts are verbatim from the feature's top activations, trimmed around the firing token.}
\label{tab:clique_contexts}
\scriptsize
\makeatletter
\makeatother
\setlength{\tabcolsep}{4pt}
\begin{tabular}{@{}lL{0.17\linewidth}L{0.60\linewidth}@{}}
\toprule
\textbf{Model/layer} & \textbf{Feature (value)} & \textbf{Context where the feature is highly active} \\
\midrule
\multicolumn{3}{@{}l@{}}{\emph{Llama-3.1-8B, layer 18 --- database}} \\
Llama-3.1-8B/18 & 7178 (MySQL) & ... procedure? \$establishFunction = mysql\_query("DROP\textbf{ FUNCTION} IF EXISTS fn\_distance\_cosine; CREATE FUNCTION fn... \newline ... to move my database model from mysql workbench to\textbf{ mysql} server. I am using the reverse engineer sql create... \\
Llama-3.1-8B/18 & 26431 (Oracle) & ..."\textgreater{}The Oracle query to execute\textless{}/param\textgreater{} \textbf{ ///} \textless{}param name="parameters"\textgreater{}Optional \newline ... guided decision-making with Oracle's Smart Manufacturing solution.\textbf{ Oracle} Cloud enables a digital thread to track product lifecycle management... \\
Llama-3.1-8B/18 & 26529 (Postgres) & ...? Table specs are: Column \textbar{} \textbf{ Type} \textbar{} Collation \textbar{} Nullable \textbar{} Default ... \newline ...? I have a php/html script to update my\textbf{ postgres}ql database. The form works alright, that is... \\
Llama-3.1-8B/18 & 31753 (MS SQL) & ...: try this: declare @id int \textbf{set} @id=1 select a.id from ... \newline ... MS Access 2007 and then use T-S\textbf{QL} to a SQL Server back end. But in MS... \\
\bottomrule
\addlinespace
\multicolumn{3}{@{}l@{}}{\emph{Llama-3.1-8B, layer 16 --- different languages}} \\
Llama-3.1-8B/16 & 2528 (ru) & ...\cyr{она и аварийные службы могут быть}\textbf{ \cyr{обеспеч}}\cyr{ены разнообразными народными дружинами }(... \newline ... \cyr{с }2010 \cyr{по }2016 \cyr{год яв}\textbf{\cyr{ля}}\cyr{лся протосингелом Иринополь}... \\
Llama-3.1-8B/16 & 3559 (es) & ...ó navegando por los mares y se conv\textbf{irt}ió en un capitán mercante, que su... \newline ... de la tormenta, el equipo de producción constr\textbf{uy}ó un tanque de agua en Leavesden Studios... \\
Llama-3.1-8B/16 & 18351 (fr) & ...rite une vaste salle de prières qui est\textbf{ dot}ée \newline ... se situent dans 4 villes différentes et\textbf{ permet}tent des échanges avec 6 compagnies de... \\
Llama-3.1-8B/16 & 28776 (de) & ... (* 1973), ägyptischer Fußball\textbf{spi}eler Hamza El-Gamal, ä... \newline ... wo sie ein College absolvierte. Ansch\textbf{ließ}end studierte sie an der Georgetown University und an... \\
\bottomrule
\addlinespace
\multicolumn{3}{@{}l@{}}{\emph{Llama-3.1-8B, layer 22 --- programming language}} \\
Llama-3.1-8B/22 & 7697 (Python) & ...Code"]), r["VillageNameInEnglish\textbf{"].}lower(), ) \textless{}\textbar{}begin\_of\_text\textbar{}\textgreater{}drinking water, which... \newline ... output = result.stdout.decode("utf-8\textbf{").}strip().split(" ") version\_tags,... \\
Llama-3.1-8B/22 & 15254 (Java) & ...StoragePath) .filter(s -\textgreater{} s.trim\textbf{().}length() \textgreater{} 0); \} @... \newline ... \{ if (!(p\_ticketRow.getTBP\textbf{().}trim().equalsIgnoreCase("0.00"))) \{ ... \\
Llama-3.1-8B/22 & 21038 (JS) & ...StringRE, ''); var keywordMatch = st\textbf{ipped}.match(unaryOperatorsRE); if (keyword... \newline ... adjusted = valueParts[ 1\textbf{ ]} ? initialInUnit + ( valueParts[... \\
\bottomrule
\addlinespace
\multicolumn{3}{@{}l@{}}{\emph{Gemma-2-9B, layer 27 --- sport}} \\
Gemma-2-9B/27 & 3935 (football) & ... his best one-man wrecking crew impersonation.\textbf{ Gilbert} terrorized Rudolph for 2.5 sacks and... \newline ... Fordham history in a single (full). He rushed\textbf{ for} 101 yards, the sixth game in... \\
Gemma-2-9B/27 & 9304 (basketball) & ... rebounds and three steals, scoring a career tying high\textbf{ of} 12 points \ldots{} Four career games in double... \newline ... Kinston back on Dec. 28.\textbf{ Mitchell} had 19 \\
Gemma-2-9B/27 & 10525 (soccer) & ... passing the ball, playing attacking attractive football, the\textbf{ players} are smiling and the shirt has a clear, broad... \newline ... recognises that. Sanchez is a good player who improves\textbf{ our} forward line, but it really doesn't look... \\
Gemma-2-9B/27 & 14852 (baseball) & ... in Fort Myers, Frates was wheeled to the\textbf{ pitcher}'s mound by former teammate and current Sox \newline ... not allow a hit until Jacoby Ellsbury doubled\textbf{ with} one out in the fourth. He struck out ... \\
\bottomrule
\addlinespace
\multicolumn{3}{@{}l@{}}{\emph{Llama-3.1-8B, layer 22 --- Canadian region}} \\
Llama-3.1-8B/22 & 3871 (BC) & ...ossa, philadelphia flyers, Roberto Luongo,\textbf{ Vancouver} Canucks Sporting News: Pronger deal... \newline ... Colville, and the like. Coastal British Columbia\textbf{ has} Emily Carr, and a strong tradition of West Coast... \\
Llama-3.1-8B/22 & 13885 (Ontario) & ... provincial government, Northumberland-Quinte West M\textbf{PP} Lou Rinaldi said the investment will result in... \newline ... Alberta. Jordan McKay and his brother, Alex,\textbf{ from} Port Perry, Ont., along with Craig and J... \\
Llama-3.1-8B/22 & 32402 (Atlantic) & ... an emaciated pilot whale, once more,\textbf{ at} Cabot's Landing. The whale was seen going... \newline ...ucto Street, Unit 5, Baddeck\textbf{,} NS, Canada, B0E 1B... \\
\bottomrule
\end{tabular}
\end{table}

\begin{table}[t]
\centering
\caption{\textbf{Neuronpedia's per-feature descriptions for the token-impure cliques.} Every
member of the five cliques in the lower block of Table~\ref{tab:cliques_main}, with the
clique-level description we assign to it and the auto-interpretability description
Neuronpedia carries for that feature on its own. Neuronpedia's description names the
clique's value for 4 of the 18 features. There are two primary modes where the single-feature descriptions fail: within a clique the descriptions either collapse onto one another (database, sport), so they cannot
separate the members at all, or they diverge onto unrelated topics (Canadian region), so the
members do not look like values of one variable. In either case, the single feature descriptions fail to capture the meaning we are able to by considering cliques of features.}
\label{tab:clique_neuronpedia}
\scriptsize
\makeatletter
\makeatother
\setlength{\tabcolsep}{4pt}
\begin{tabular}{@{}lL{0.17\linewidth}L{0.60\linewidth}@{}}
\toprule
\textbf{Model/layer} & \textbf{Feature (our value)} & \textbf{Neuronpedia description of that feature} \\
\midrule
\multicolumn{3}{@{}l@{}}{\emph{Llama-3.1-8B, layer 18 --- our description: database}} \\
Llama-3.1-8B/18 & 7178 (MySQL) & commands and terms related to MySQL database operations \\
Llama-3.1-8B/18 & 26431 (Oracle) & terms related to database connectivity and character encoding issues \\
Llama-3.1-8B/18 & 26529 (Postgres) & references to programming or database functions and their syntax \\
Llama-3.1-8B/18 & 31753 (MS SQL) & programming commands and syntax related to database queries \\
\bottomrule
\addlinespace
\multicolumn{3}{@{}l@{}}{\emph{Llama-3.1-8B, layer 16 --- our description: different languages}} \\
Llama-3.1-8B/16 & 2528 (ru) & technical terms and jargon, particularly in a specific context related to software or technical specifications \\
Llama-3.1-8B/16 & 3559 (es) & terms related to legal and ethical issues surrounding ownership and responsibility \\
Llama-3.1-8B/16 & 18351 (fr) & details regarding construction projects and architectural elements \\
Llama-3.1-8B/16 & 28776 (de) & words related to engineering and technical achievements \\
\bottomrule
\addlinespace
\multicolumn{3}{@{}l@{}}{\emph{Llama-3.1-8B, layer 22 --- our description: programming language}} \\
Llama-3.1-8B/22 & 7697 (Python) & structured data and referential elements in programming or data analysis contexts \\
Llama-3.1-8B/22 & 15254 (Java) & programming syntax and structure related to code functions and data handling \\
Llama-3.1-8B/22 & 21038 (JS) & JavaScript code and programming-related functions \\
\bottomrule
\addlinespace
\multicolumn{3}{@{}l@{}}{\emph{Gemma-2-9B, layer 27 --- our description: sport}} \\
Gemma-2-9B/27 & 3935 (football) & sports statistics and player performance metrics \\
Gemma-2-9B/27 & 9304 (basketball) & statistics related to performance metrics in basketball \\
Gemma-2-9B/27 & 10525 (soccer) & phrases related to soccer players and their performances \\
Gemma-2-9B/27 & 14852 (baseball) & elements related to sports statistics and player performance \\
\bottomrule
\addlinespace
\multicolumn{3}{@{}l@{}}{\emph{Llama-3.1-8B, layer 22 --- our description: Canadian region}} \\
Llama-3.1-8B/22 & 3871 (BC) & phrases related to sports teams and their dynamics \\
Llama-3.1-8B/22 & 13885 (Ontario) & references to local government and transit funding \\
Llama-3.1-8B/22 & 32402 (Atlantic) & references to specific locations and events related torvation efforts \\
\bottomrule
\end{tabular}
\end{table}

\section{Geometric Interpretation of ME Cliques: additional results}
\label{app:geo_interp}
\begin{figure}[ht]
    \centering
    \includegraphics[width=1.0\linewidth]{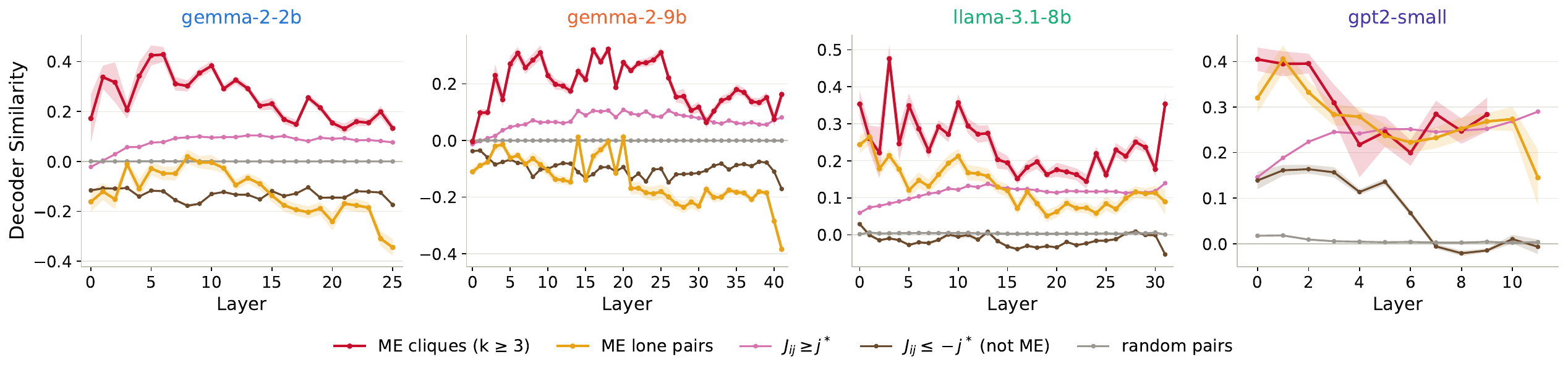}
    \caption{\textbf{Decoder similarity across depth.} ME cliques (red) are the ones with the most similar directions. ME pairs (yellow), in the case of Gemma-2-2B and Gemma-2-9B, are anti-aligned with one another. In Llama-3.1-8B and GPT-2 Small, on the other hand, we see that ME pairs are generally very similar to each other, akin to ME cliques. Random pairs (gray) are orthogonal, as is expected by superposition. Positively coupled pairs are moderately similar, showing an increase with depth. The $\Jij \leq -j^*$ pairs (brown) show that both conditions of mutual exclusivity define this geometric property. It is not merely that features in an ME clique repel each other, it is also that they have similar neighborhoods.}
    \label{fig:decoder-sim-depth}
\end{figure}

\begin{figure}[ht]
    \centering
    \includegraphics[width=1.0\linewidth]{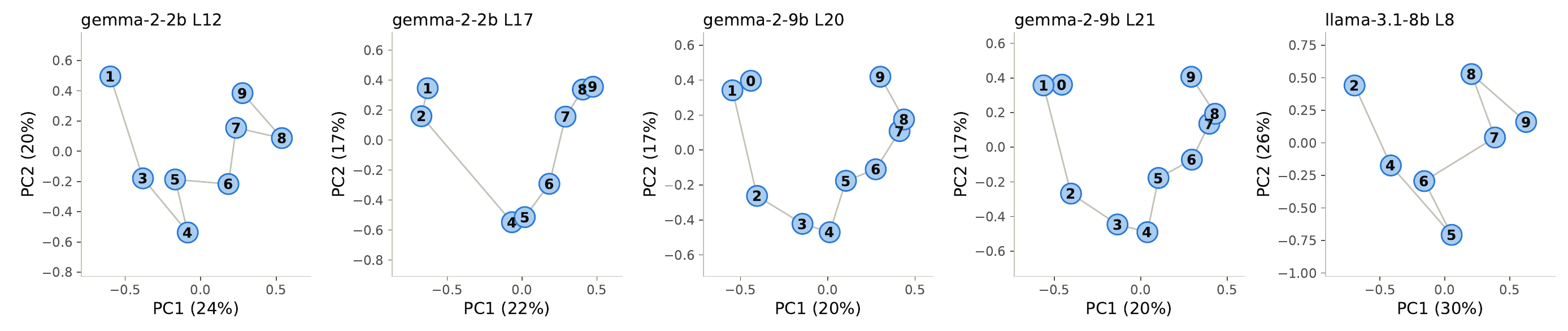}
    \caption{\textbf{Other examples of 2D PCA plots of ordered cliques.} Across models, we see that the ordering of digit cliques is present to varying degrees in the first two PC's. Generally, however, the digits seem to lie on an arc around the mean decoder direction. These projections do not capture a high amount of the variance, yet the geometric arrangement of the order information is made clear.}
    \label{fig:2d-decoder-app}
\end{figure}

In this appendix we report additional results about the geometric interpretation of ME features. 
Figure~\ref{fig:decoder-sim-depth} shows the decoder similarity for lone pairs of ME features (yellow) and ME pairs belonging to cliques (red). Clique pairs are the ones with the most similar directions. Lone pairs (yellow), in the case of Gemma-2-2B and Gemma-2-9B, are anti-aligned with one another. In Llama-3.1-8B and GPT-2 Small, on the other hand, we see that ME pairs are generally very similar to each other, akin to ME cliques. Random pairs (gray) are orthogonal, as is expected by superposition. Positively coupled pairs are moderately similar, showing an increase with depth. The $\Jij \leq -j^*$ pairs (brown) show that both conditions of mutual exclusivity define this geometric property. 
Table~\ref{tab:pc1-rho} shows the rank correlation between ordered cliques and their first principal component (PC1).
Figure~\ref{fig:2d-decoder-app} reports additional examples of two-dimensional PCA plots of ordered cliques.
\begin{table}[ht]
\centering
\begin{tabular}{lrrr}
\toprule
model & $n$ & $|\rho(\mathrm{PC1}, \text{value})|$ &  Totally ordered \\
\midrule
Gemma-2-2B & 58 & 0.69 $\pm$ 0.04 & $12\%$ \\
Gemma-2-9B & 138 & 0.71 $\pm$ 0.02 & $13\%$\\
Llama-3.1-8B & 19 & 0.78 $\pm$ 0.05 & $21\%$\\
\bottomrule
\end{tabular}
\caption{\textbf{Rank correlation between ordered cliques and their first PC.} For an ordered clique, we take the ordering of the feature labels given by the first PC. We compare this ordering to the true ordering (i.e. for digits $0-1-2-\cdots -9$). We compute the rank correlation between these two orderings and find that in many cases the first PC completely orders the values (totally ordered). This demonstrates that within a clique, low-dimensional structure encodes the semantic relationships between features. Since sign of PC's is arbitrary, we consider the absolute value of this correlation.}
\label{tab:pc1-rho}
\end{table}

\section{Further Steering results and details }\label{app:steering}

\paragraph{Alternative feature baseline.}
To test whether the effect is specific to the ME features, we replace $f_t$ with a variety of alternative features: (i) the most strongly \emph{positively} coupled feature (largest $J_{sp}$); (ii) the most strongly
negatively coupled feature that is not an ME feature of that layer (low co-activation without the
neighborhood similarity); (iii) the feature with the highest neighborhood similarity
$\cos(J_s^+, J_p^+)$ that is not an ME feature (similar neighborhood without exclusion); and (iv) random features. Clique members
and the ME target are never used as partners. If ME features were merely strongly coupled or merely
neighborhood-similar directions, one of these partners would close the gap as well.

\paragraph{Vanilla feature-selection baseline.}
We additionally compare ME features against a standard activation-based feature selection procedure~\citep{templeton2024scaling, wu2025axbench}. For each token $u$ associated with an ME feature, over the same corpus of text used to fit the co-activation graphs, we find all occurrences of $u$ and record activations of all alive SAE features. 
We select the feature with the highest mean activation across these occurrences, including zeros, and refer to it as the \emph{vanilla feature} for $u$. We then repeat each substitution experiment using the vanilla features selected for $s$ and $t$ in place of the corresponding ME features. Because this procedure selects features independently for each token, the same vanilla feature can be selected for multiple tokens; when the source and target tokens select the same feature, the substitution is zero by definition. Such cases are excluded from our results.

\begin{figure}
    \centering
    \includegraphics[width=\linewidth]{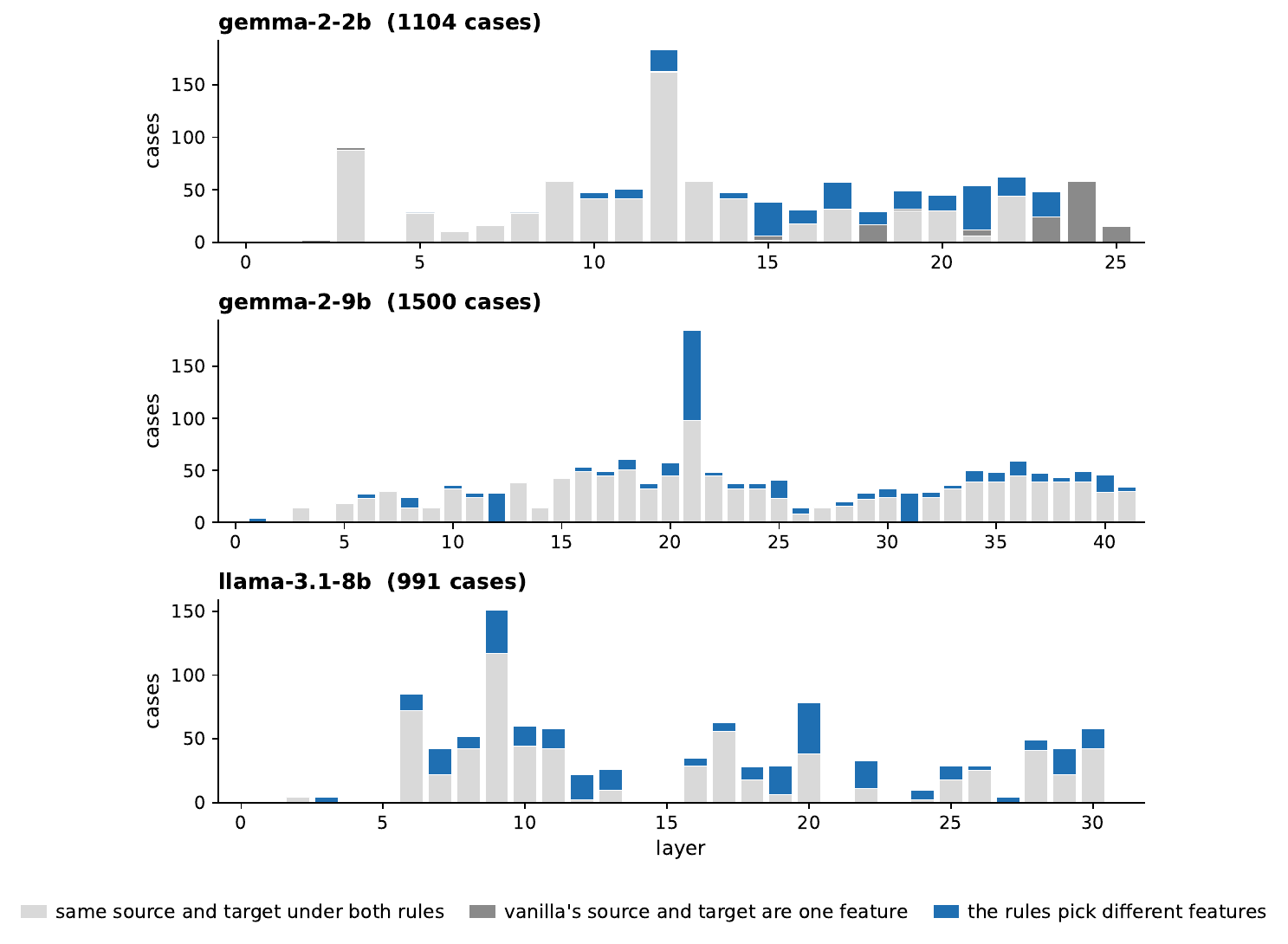}
    \caption{\textbf{Selection rule cases}. Comparing ME feature selection to vanilla feature selection can result in one of three cases: both methods agree (gray), vanilla selection collapses to choosing the same feature twice for two values (dark gray), or vanilla selection still differentiates two features and they are different than the features ME selects (blue). We compare the GC on the latter case because it is the only nontrivial comparison between the two feature selection methods.}
    \label{fig:sel_cases}
\end{figure}

\paragraph{Gap-closure across cliques}

\begin{figure}
    \centering
    \includegraphics[width=1.0\linewidth]{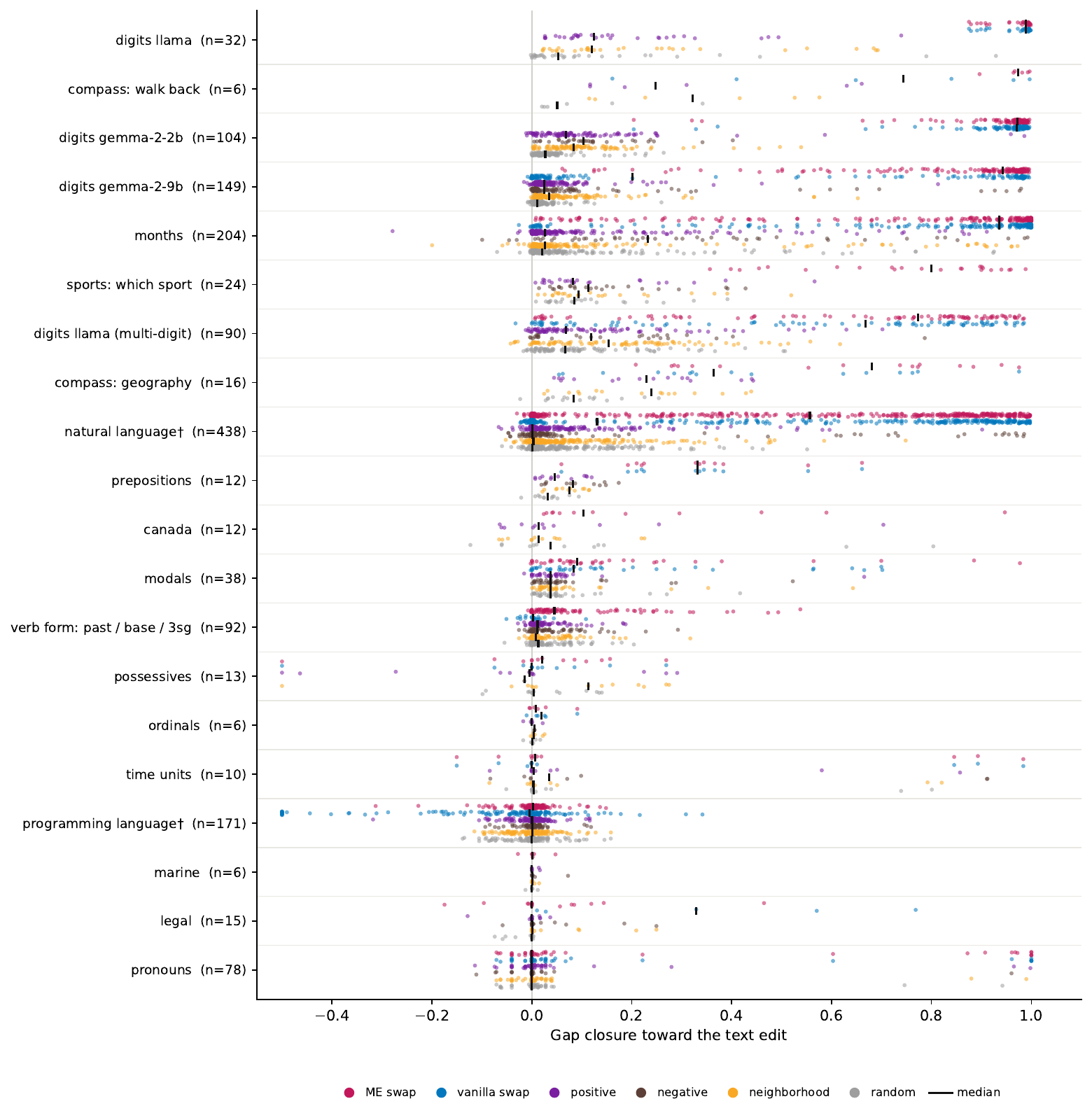}
    \caption{\textbf{Gap closure across cliques and models.} Each point is one substitution (source value $\to$ target value); black ticks mark medians. We swap the source feature for its ME partner (red) or for one of four controls: the most positively coupled partner (purple), the most negatively coupled non-ME feature (brown), the most neighborhood-similar non-ME feature (yellow), and a norm-matched random direction (gray). We also compare to pairs of (source, target) features found using activation based selection (vanilla swap, blue). Digits are shown separately for Gemma-2-2B, Gemma-2-9B and Llama-3.1-8B. Every other row pools the models in which that clique was found. Natural language and programming language are marked with a $\dagger$ since the target text swap for those cases is not a single token. In those cases, we measure the Jensen-Shannon divergence between the swapped text and the target text.}
    \label{fig:gc_distribution}
\end{figure}

Figure~\ref{fig:gc_distribution} displays GC for all pairs tested for the steering experiments.

\paragraph{Low-purity clique steering} We were unable to provide an extensive analysis of steering with low-purity cliques in this work. With our current experimental setup, we found it difficult to automate the production of source and target sentences for low-purity feature pairs. The high-purity features did not pose this problem since producing source and target sentences only require changing a single token. In the low-purity cases, it is less obvious which tokens are relevant to the model's generation, and so producing counterfactual sentences must be done by hand. We hope to investigate this in future work since these features, because of their low-purity, seem to encode conceptual, rather than lexical, information. The steering effects of these features may be harder to characterize, yet provide more nuanced control of model output. 

\begin{figure}
    \centering
    \includegraphics[width=\linewidth]{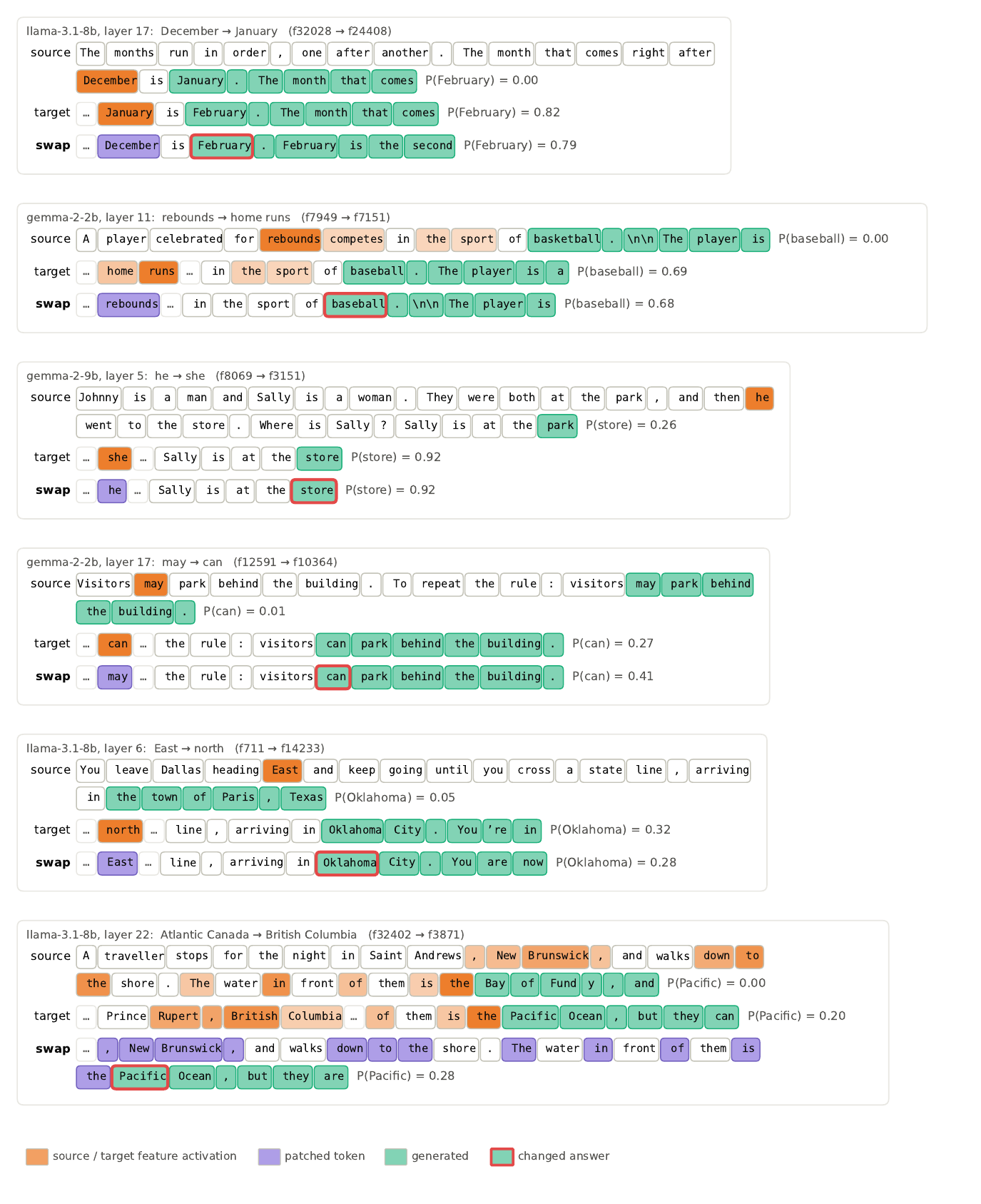}
    \caption{\textbf{More examples of swap interventions with ME features.} Here we showcase six more examples of the swap intervention with a pair of ME features. We have months, sports, pronouns, verbs, compass directions, and Canadian regions. Format follows Figure~\ref{fig:steer_examples}.}
    \label{fig:steering_exampels_appendix}
\end{figure}

\begin{figure}
    \centering
    \includegraphics[width=\linewidth]{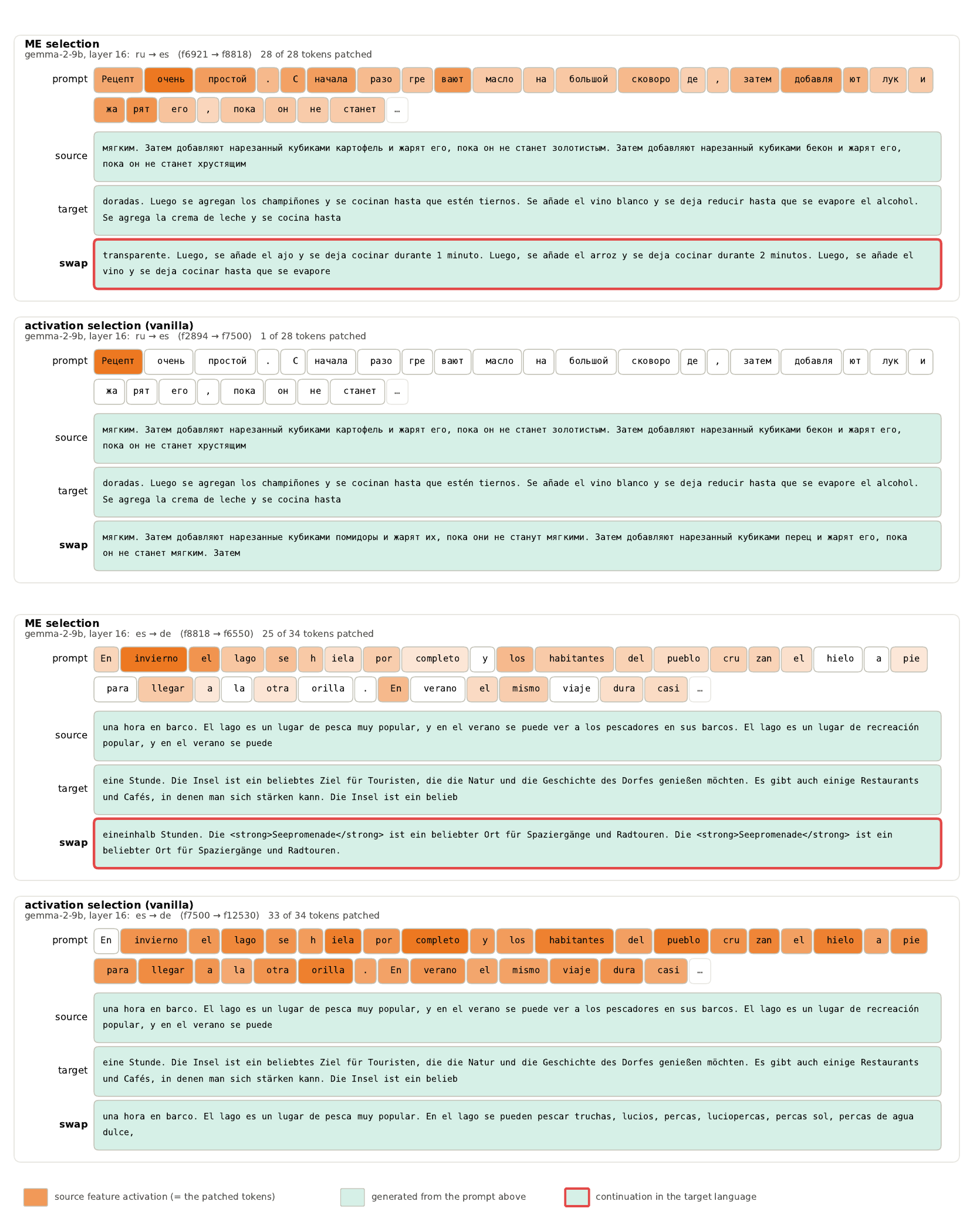}
    \caption{\textbf{Language feature steering, ME vs. vanilla.} Here we provide two examples of the swap intervention on the language features we found with ME. We compare to vanilla selection features for the same languages, showcasing different ways in which the vanilla selected features fail to steer to the target language. In the first case, we see the vanilla features are sparsely active. In the second case, we see that the vanilla selected features are active on a wide range of tokens, yet fail to steer to the target language. In this specific case, in fact, the vanilla features are active on \emph{more} tokens than the ME features, yet ME succeeds in steering and vanilla fails.}
    \label{fig:lang_me_vs_vanilla}
\end{figure}

\section{GPT-2 Small discrepancies}\label{app:gpt2}

GPT-2 Small departs from the other three models in three places, which we collect here.

\paragraph{Lone pairs versus cliques.}
In the other three models, ME pairs inside cliques have both higher neighborhood similarity and stronger negative couplings than lone pairs in almost every layer (Figures~\ref{fig:lone_vs_cliques_main} and~\ref{fig:me-pairs-vs-cliques}). In GPT-2 Small, pairs in cliques still have stronger negative couplings and higher ME degree, but their neighborhood similarity exceeds that of lone pairs in only 4 of 12 layers. GPT-2 Small yields only 39 cliques across its 12 layers, so these per-layer comparisons rest on few pairs.

\paragraph{Describability and clique size.}
In the other models, the share of ME sets that the LLM judge describes as a single type (\texttt{YES}) rises monotonically with size (Figure~\ref{fig:yes_panel}). In GPT-2 Small it stays low and does not rise monotonically: 5\% for lone pairs and 14\%, 12\% and 20\% for $k = 3$, $4$ and $\geq 5$, based on only 21, 8 and 10 cliques. Describable GPT-2 Small cliques also do not have higher ME degree (Figure~\ref{fig:verdict-vs-quality}). One possible explanation is the SAE: GPT-2 Small uses a ReLU SAE with a $32\times$ expansion factor, much larger than the others (Table~\ref{tab:saes}). A wider dictionary may split the values of a type into narrower, less interpretable features~\citep{chanin2024a}.

\paragraph{Decoder geometry.}
In both Gemma models, lone ME pairs and strongly negatively coupled non-ME pairs have anti-aligned decoder directions; in GPT-2 Small both are positively aligned (mean cosine $0.27$ and $0.08$), with Llama-3.1-8B in between (Figures~\ref{fig:decoder-sim} and~\ref{fig:decoder-sim-depth}). This is less surprising given how crowded GPT-2 Small's dictionary is. For every feature in every layer, we compute the cosine similarity between its decoder direction and that of its nearest neighbor, then average over features and layers. This nearest-neighbor similarity is $0.545$ in GPT-2 Small, compared with $0.264$, $0.230$ and $0.339$ for Gemma-2-2B, Gemma-2-9B and Llama-3.1-8B. Random pairs remain orthogonal in all models, so the crowding is local: GPT-2 Small features typically have a much closer neighbor, which makes aligned pairs common regardless of how they are coupled. This is consistent with its larger expansion factor, and may also reflect that it is the only ReLU SAE we study.

\end{document}